\documentclass{article}
\usepackage[preprint]{neurips_2026}
\usepackage[utf8]{inputenc}
\usepackage[T1]{fontenc}
\usepackage{hyperref}
\usepackage{url}
\usepackage{booktabs}
\usepackage{amsmath,amssymb,amsthm}
\usepackage{graphicx}
\usepackage{array}
\usepackage{enumitem}
\usepackage{microtype}
\usepackage{xcolor}

\definecolor{linkblue}{RGB}{26,61,124}
\definecolor{querycolor}{RGB}{176,32,32}
\hypersetup{colorlinks=true,allcolors=linkblue}
\definecolor{hlkey}{RGB}{255,236,179}
\definecolor{hlgood}{RGB}{212,237,218}
\definecolor{hlbad}{RGB}{248,215,218}
\definecolor{halltext}{RGB}{170,40,30}
\newcommand{\shade}[2]{\smash{\setlength{\fboxsep}{1.5pt}\colorbox{#1}{\rule[-2.4pt]{0pt}{9.6pt}#2}}}
\newcommand{\key}[1]{\shade{hlkey}{#1}}
\newcommand{\good}[1]{\shade{hlgood}{#1}}
\newcommand{\bad}[1]{\shade{hlbad}{#1}}
\newcommand{\hall}[1]{\textcolor{halltext}{#1}}
\newtheorem{proposition}{Proposition}
\newif\ifshowqueries
\showqueriesfalse    
\DeclareRobustCommand{\aq}[1]{\ifshowqueries\textsuperscript{\,{\hypersetup{linkcolor=querycolor}\textcolor{querycolor}{\textbf{\ref{#1}}}}}\fi}

\newcommand{\IAmP}{IAm\textsubscript{POLEmut}}
\newcommand{\IICmP}{IICm\textsubscript{p53abn}}
\newcommand{\PLM}{P_{\mathrm{LM}}}
\newcommand{\PERM}{P_{\mathrm{ERM}}}
\newcommand{\Plam}{P_{\lambda}}
\newcommand{\Csup}{C_{\mathrm{sup}}}
\newcommand{\Clead}{C_{\mathrm{lead}}}
\newcommand{\LM}{\mathrm{LM}_{\theta}}
\newcommand{\VLM}{\mathrm{VLM}_{\phi}}
\newcommand{\pr}[1]{\pi_{\mathrm{#1}}}
\newcommand{\prD}[1]{\pi_{\mathrm{D}}^{(#1)}}
\newcommand{\fone}{f^{(1)}}
\newcommand{\ftwo}{f^{(2)}}
\newcommand{\cY}{\mathcal{Y}}
\newcommand{\cD}{\mathcal{D}}
\newcommand{\cV}{\mathcal{V}}
\newcommand{\cN}{\mathcal{N}}
\newcommand{\thr}{\tfrac{\lambda}{1-\lambda}}
\newenvironment{promptlisting}
  {\par\vspace{5pt}\hrule height 0.4pt\vspace{4pt}\begingroup\footnotesize\raggedright
   \setlength{\parindent}{0pt}\setlength{\parskip}{0pt}\setlength{\baselineskip}{9pt}}
  {\par\endgroup\vspace{4pt}\hrule height 0.4pt\medskip}
\newcommand{\pl}[2]{\hangindent=\dimexpr#1em+1.5em\relax\hangafter=1\noindent\hspace*{#1em}#2\par}
\newcommand{\pgap}{\vspace{4pt}}
\makeatletter
\newcommand{\appendixcontentson}{%
  \let\apc@addcontentsline\addcontentsline
  \renewcommand{\addcontentsline}[3]{%
    \def\apc@ext{##1}\def\apc@toc{toc}%
    \ifx\apc@ext\apc@toc \apc@addcontentsline{apc}{##2}{##3}%
    \else \apc@addcontentsline{##1}{##2}{##3}\fi}%
  \@ifundefined{hypersetup}{}{\hypersetup{bookmarkstype=apc}}}
\newcommand{\appendixcontents}{%
  \par\medskip\noindent\textbf{Contents}\par\nobreak
  \begingroup\setlength{\parskip}{0pt}\setcounter{tocdepth}{2}\@starttoc{apc}\endgroup\medskip}
\makeatother
\title{Guideline-Grounded Neuro-Symbolic Inference for\\
       Explainable Endometrial Cancer Staging}

\author{%
  Rushitha Santhoshi Mamidala$^{\dagger}$ \\
  \texttt{sreerushitha@usf.edu}
  \And
  Adrian Kohut$^{\ddagger\S}$ \\
  \texttt{akohut@usf.edu}
  \AND
  John Michael Templeton$^{*\dagger\P\S\ddagger}$ \\
  \texttt{jtemplet@usf.edu}
  \And
  Ankur Mali$^{*\dagger\ddagger}$ \\
  \texttt{ankurarjunmali@usf.edu}
  \AND
  \normalfont\small
  \begin{tabular}[t]{@{}c@{}}
    $^{\dagger}$Bellini College of Artificial Intelligence, Cybersecurity and Computing,\\
    University of South Florida, Tampa, FL 33613\\
    $^{\ddagger}$Tampa General Hospital Cancer Institute, Tampa, FL 33606\\
    $^{\S}$Morsani College of Medicine, University of South Florida\\
    $^{\P}$College of Engineering -- Medical Engineering, University of South Florida\\
    $^{*}$Equal contribution as principal investigators
  \end{tabular}
}

\begin{document}

\maketitle

\begin{abstract}
The 2023 revision of the FIGO staging system for endometrial cancer integrates molecular
classification with anatomical and histopathological criteria. Because the revised stages cannot
be derived from earlier stages by a fixed mapping, existing cohorts must be restaged case by
case, and automated restaging is clinically useful only if it is accurate, adaptable to guideline
revisions, and verifiable by clinicians. We present EndoRetoMaton, to our knowledge the first
neuro-symbolic approach to endometrial cancer staging, within a pipeline that assigns FIGO 2023
stages to unstructured pathology reports. Scanned reports are transcribed by a vision-language
model. A locally deployed large language model (LLM) then extracts the staging-relevant
findings with an expert-designed prompt, post-processes them, and classifies the extent of
disease, and a rule applied to this classification selects the guideline prompt and the
knowledge base for either Stages I--II or Stages III--IV. The stage is assigned by
EndoRetoMaton, which couples the LLM with a retrieval automaton constructed over a knowledge
base of FIGO 2023 staging cases and interpolates the retrieved next-token distribution with that
of the LLM at every decoding step. Staging knowledge is thereby held outside the model
parameters, where it can be revised without retraining and where each generated token can be
traced to the knowledge-base entries that supported it. We show analytically that the
interpolation acts as a bounded and selective correction of the LLM: with interpolation weight
$\lambda$, retrieval can change a decoding decision only if the margin of the LLM is below
$\lambda/(1-\lambda)$, and, when the retrieved entries encode valid stages, it does not increase
the probability of a label outside the guideline. On 95 held-out TCGA reports annotated by
gynecologic oncologists, the full system attains a substage accuracy of 92.63\%, compared with
56.84\% for the same LLM prompted without guidelines and 90.53\% for guideline prompts without
retrieval. All 95 of its predictions are valid FIGO 2023 substages, whereas the LLM prompted
without guidelines returns eight labels outside the staging system, including a hallucinated
substage.\aq{q:invalid} An error analysis that combines clinical review, attention-based
attribution, and counterfactual edits attributes the residual errors to single higher-order
findings that override the remaining evidence, narrowly defined stage boundaries, findings that
reports written under FIGO 2009 do not state, and inconsistencies in the reference labels. Code
is available at \url{https://github.com/TKAI-LAB-Mali/endometrialCancer}.
\end{abstract}

\begin{figure}[t]
  \centering
  \includegraphics[width=\linewidth]{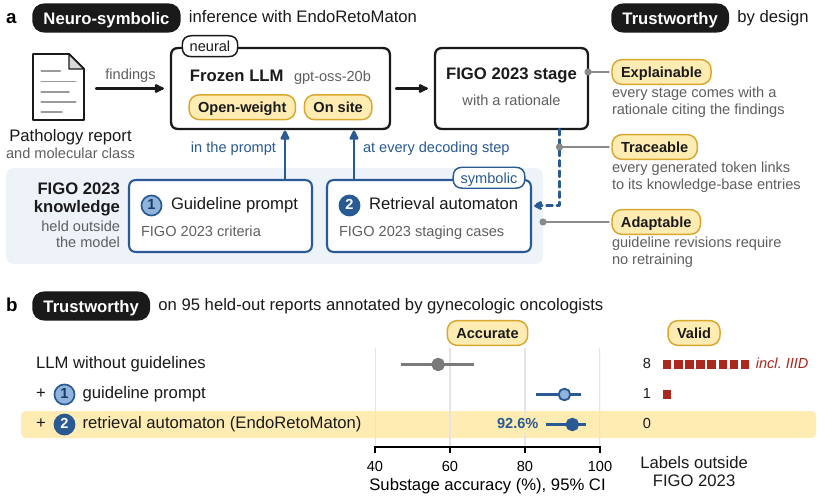}
  \caption{EndoRetoMaton stages endometrial cancer under FIGO 2023 by neuro-symbolic inference
  that is explainable, traceable, and adaptable by design and accurate and valid on held-out
  reports, the properties on which clinical trust in an assigned stage depends. (a)~A frozen,
  open-weight LLM (gpt-oss-20b) that runs on site assigns the stage from the findings extracted from a
  pathology report and from the molecular classification. FIGO 2023 knowledge is held outside
  the model and enters inference through (1)~the guideline prompt and (2)~a retrieval automaton
  over a knowledge base of FIGO 2023 staging cases, whose next-token distribution is
  interpolated with that of the LLM at every decoding step. The dashed arrow marks the link
  from each generated token to the knowledge-base entries retrieved for it. (b)~Substage
  accuracy with 95\% Wilson confidence intervals on the 95 held-out test reports for the LLM
  prompted without guidelines (Base-LLM), with guideline prompts (Dual-LLM), and with guideline
  prompts and retrieval (Dual-ERM, the full system, shaded). Each square marks one prediction
  that is not a FIGO 2023 label (Section~\ref{sec:invalid}); the eight returned by the LLM
  prompted without guidelines include the hallucinated substage IIID.}
  \label{fig:overview}
\end{figure}
% =============================================================================================
\section{Introduction}
\label{sec:intro}

Uterine corpus cancer, commonly referred to as endometrial cancer, is among the most common
gynecologic malignancies and among the five leading causes of cancer death in women in the
United States, with age-adjusted incidence and mortality rates of 42.3 and 8.8 per 100,000,
respectively \citep{siegel2026cancer}. In 2023, the International Federation of Gynecology and
Obstetrics (FIGO) revised its staging system for endometrial cancer to integrate molecular
classification with anatomic extent \citep{berek2023figo}. The molecular substages carry
distinct prognoses: among early-stage tumors, \textit{POLE}-mutated disease has a favorable
prognosis irrespective of anatomic extent, whereas p53-abnormal disease is aggressive and has a
poor prognosis \citep{berek2023figo}. Because restaging under FIGO 2023 shifts prognosis
non-uniformly across stages \citep{senguttuvan2024uterine}, a 2023 stage cannot be obtained
from an earlier stage by a fixed mapping, and each case must be reassigned from its findings.

Cancer registries, retrospective outcome studies, and clinical trial eligibility criteria all
depend on cases that are staged under a common system. Manual restaging of historical cohorts is
labor-intensive and subject to inter-observer variability, and the adoption of a revised system
is slowed by the widespread use of earlier versions and their integration into existing clinical
infrastructure \citep{abu2025nccn}. An automated restaging method is useful in this
setting only if it is accurate, if each assignment can be verified against the evidence that
supports it, and if a revised guideline can be accommodated without substantial redevelopment.
These three requirements, accuracy, verifiability, and adaptability, determine whether
clinicians can trust the assigned stages.

Pathology reports contain most of the information required for staging, including tumor
characteristics, depth of invasion, lymph node involvement, evidence of metastasis, and, in some
cases, molecular results. These reports are unstructured, vary in format across institutions,
and embed the staging-relevant findings in narrative text
\citep{lenain2019machine,lopez2022natural}. Large language models (LLMs) can extract such
findings and reason over staging criteria. However, the parametric knowledge of an LLM is fixed
by its training data and does not necessarily reflect a revision such as FIGO 2023 unless the
model is retrained, fine-tuned, or supplied with external knowledge
\citep{pavlick2023symbols,lewis2020retrieval,ding2023parameter,brown2020language}, and it is difficult to
verify that a particular prediction follows the current criteria. Few-shot and chain-of-thought
(CoT) prompting improve task performance and adherence to a prescribed reasoning or output
format, but they do not guarantee guideline-compliant predictions
\citep{brown2020language,wei2022chain}. Furthermore, the accuracy of prompted LLMs also declines as the symbolic complexity of a task increases
\citep{dave2024investigating}.

Neuro-symbolic methods address this limitation by combining a neural language model with
explicit symbolic knowledge that can be inspected and that guides inference without modifying
the model parameters
\citep{alon2022neuro,fang2024large,d2009neural,besold2021neural,manhaeve2018deepproblog}.
Local RetoMaton \citep{pmlr-v284-mamidala25a} is a retrieval-based method of this kind. It
represents a task-specific knowledge base through the hidden-state embeddings of the LLM,
organizes the resulting entries into an automaton, and traverses the states of this automaton
during inference so that retrieval remains confined to knowledge that is relevant to the
current context. Because retrieval follows explicit transitions between datastore entries, each
prediction can be traced to the entries that informed it. The method also operates on a locally
deployed model, which is an important consideration in clinical settings. Local RetoMaton has
previously been evaluated on reading-comprehension and mathematical-reasoning benchmarks
\citep{pmlr-v284-mamidala25a}. Automata are one form of such knowledge, and neural sequence models that are coupled with an
automaton or an explicit memory admit formal analysis of what they compute and of their
stability \citep{mali2020neural,mali2023computational,stogin2024provably}.

In this work, we adapt Local RetoMaton to the FIGO 2023 restaging of endometrial cancer (Figure~\ref{fig:overview}), a task
in which the criteria are hierarchical and interdependent and the stage depends jointly on
pathological and molecular findings. Our contributions are as follows.
\begin{itemize}[itemsep=3pt]
  \item We introduce \textbf{EndoRetoMaton}, to our knowledge the first neuro-symbolic approach
        to endometrial cancer staging. EndoRetoMaton couples a locally deployed LLM with a
        retrieval automaton built over a knowledge base of augmented cases that covers all FIGO
        2023 stages. The staging knowledge is external to the LLM and can be revised when the
        guideline changes, without retraining.
  \item We develop a \textbf{verifiable pipeline} that maps scanned pathology reports of
        heterogeneous format to FIGO 2023 stages through transcription, expert-prompted feature
        extraction, post-processing, classification of the extent of disease, and stage
        assignment (Figure~\ref{fig:pipeline}, Table~\ref{tab:pipeline}). Every step produces a
        structured intermediate output, and the final step additionally produces a rationale, so
        that each assignment can be checked step by step.
  \item We provide an \textbf{analytical characterization} of the interpolated decoding
        distribution (Section~\ref{sec:theory}). Retrieval with weight $\lambda$ changes the
        distribution of the LLM by at most $\lambda$ in total variation, can alter a decoding
        decision only if the margin of the LLM is below $\lambda/(1-\lambda)$, and, when the
        retrieved entries encode valid stages, does not increase the probability of a label
        outside FIGO 2023.
  \item We conduct an \textbf{empirical evaluation} of three staging configurations, each with
        and without EndoRetoMaton, on 95 held-out TCGA pathology reports with expert-annotated
        FIGO 2023 stages. The full system attains a substage accuracy of 92.63\%, compared with
        56.84\% for the same LLM prompted without guidelines and 90.53\% for guideline prompts
        without retrieval, and retrieval improves accuracy in every configuration. All
        predictions of the full system are valid FIGO 2023 substages, whereas the LLM prompted
        without guidelines returns eight labels outside the staging system, including a
        hallucinated substage.
  \item We present an \textbf{error analysis} based on clinical review, attention-based
        attribution, and counterfactual edits, which attributes the residual errors to the
        hierarchical structure of the FIGO criteria, narrowly defined stage boundaries, findings
        that the reports do not state, and inconsistencies in the reference labels. We further
        show that token-level retrieval diagnostics identify gaps in the knowledge base, two of
        which were corrected during development.
\end{itemize}

% =============================================================================================
\section{Related Work}
\label{sec:related}

\paragraph{Classical pipelines.}
Early systems for cancer staging from clinical text extract findings with conventional natural
language processing and assign the stage with a supervised classifier. Support vector machines,
decision trees, gradient boosting, and logistic regression have been applied to lung cancer
staging from radiology reports \citep{al2025predicting} and to prostate cancer staging from
pathology reports \citep{lenain2019machine}. \citet{chizhikova2025automatic} applied a RoBERTa-based
classifier to features extracted with rule-based methods, such as regular expressions, for the
TNM staging of colorectal cancer from radiology reports. Although these pipelines are
structured, their features are engineered for a specific task and classifier, which limits
their generalization.

\paragraph{LLM-based extraction and staging.}
Prompted LLMs can extract structured diagnostic and histopathological information from
free-text pathology reports, as demonstrated for colorectal cancer and neuropathology
\citep{Truhn2024GPT} and for lung cancer and pediatric osteosarcoma
\citep{huang2024critical}. Converting the extracted findings into a standardized stage is a
harder problem. \citet{ishida2025real} staged gynecologic cancers directly from unstructured
reports, deriving the T and N categories mainly from pathology reports through prompting and
inferring the M category from radiology findings. \citet{mali2025chain} applied CoT prompting to
endometrial cancer pathology reports for feature extraction, staging under the AJCC and FIGO
guidelines, the generation of summaries for clinicians and patients, and expert-in-the-loop
refinement. Both approaches achieve high accuracy without fine-tuning, but their staging
performance depends largely on the underlying frozen LLM.

\paragraph{External memory and model adaptation.}
\citet{lee2025knowledge} combined prompting with external memory to extract T and N stages from
breast cancer pathology reports. Their two methods, Knowledge Elicitation with Long-Term Memory
(KEwLTM) and Knowledge Elicitation with Retrieval-Augmented Generation (KEwRAG), provide the
model with domain rules that are either induced from unannotated reports or retrieved at
inference time. In both methods the rules reach the frozen model through its prompt, and
prompt-based methods are sensitive to input variation and may yield inconsistent outputs.
Comparative studies of LLM-based staging \citep{martin2026towards,saluja2025cancer} report
that CoT prompting improves zero-shot accuracy and that instruction-tuned and fine-tuned models
perform better still, even at smaller scales, because their outputs conform more closely to
staging terminology and label conventions. The same error patterns nevertheless recur across
models: adjacent stages are confused, and advanced stages are misclassified when clinical
criteria are not strictly enforced. The persistence of these errors after fine-tuning suggests
that the models rely on learned correlations rather than on the clinical criteria.

\paragraph{Endometrial cancer.}
Automated staging of endometrial cancer remains comparatively unexplored. Existing approaches
rely on classification, prompting, or model adaptation, and provide limited means of
incorporating an updated staging guideline explicitly into inference. A clinical
decision-support system must, in addition, produce stage assignments that are reproducible and
that clinicians can verify against the evidence. EndoRetoMaton addresses both requirements by
encoding FIGO 2023 staging knowledge in a weighted automaton that participates directly in LLM
inference. To our knowledge, no neuro-symbolic method has previously been proposed for
endometrial cancer staging.

% =============================================================================================
\section{Methods}
\label{sec:methods}

\begin{figure}[t]
  \centering
  \includegraphics[width=\linewidth]{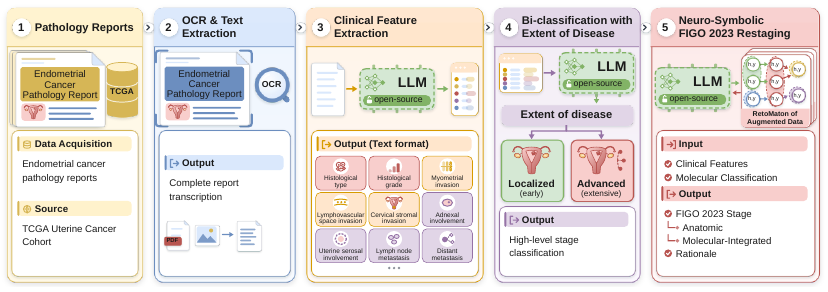}
  \caption{Overview of the pipeline for the FIGO 2023 restaging of endometrial cancer from
  pathology reports. (1)~TCGA uterine cancer pathology reports with expert-annotated FIGO 2023
  stages. (2)~Transcription of the scanned report into a digital report. (3)~Extraction of the
  staging-relevant clinicopathological features with an expert-curated prompt, followed by
  prompt-based post-processing of the extracted features. (4)~Classification of the extent of
  disease as uterus-confined (Bucket~1, Stages I--II; ``Localized'' in the figure) or
  metastasized (Bucket~2, Stages III--IV; ``Advanced'' in the figure); a regular-expression
  rule applied to the output selects the guideline prompt and the knowledge base of the
  corresponding bucket. (5)~Stage assignment with EndoRetoMaton from the post-processed
  features and the molecular classification, which yields the anatomic stage, the
  molecular-integrated stage, the FIGO 2023 stage, and a rationale. The figure depicts the full
  system (Dual-ERM); Table~\ref{tab:pipeline} lists every step for all staging configurations.}
  \label{fig:pipeline}
\end{figure}

\subsection{Problem formulation and overview}
\label{sec:formulation}

Let $x$ denote a scanned pathology report and let
$c\in\{\text{\textit{POLE}mut},\,\text{MMRd},\,\text{NSMP},\,\text{p53abn}\}$ denote the
molecular classification of the corresponding tumor. Let $\cY$ denote the set of FIGO 2023
stage labels, which we partition by extent of disease into the labels of Stages I--II, $\cY_1$,
and the labels of Stages III--IV, $\cY_2$. Given $(x,c)$, the task is to predict the stage
$y\in\cY$ assigned by expert annotators and to provide a rationale that relates the prediction
to the findings stated in the report.

The pipeline (Figure~\ref{fig:pipeline}, Table~\ref{tab:pipeline}) is a composition of prompted
model calls. We write $\VLM(\,\cdot\,;\pi)$ for the output of a vision-language model under a
prompt $\pi$ and $\LM(\,\cdot\,;\pi)$ for the output of the LLM with parameters $\theta$ under a
prompt $\pi$. Three calls, which are shared by all systems evaluated in this work, convert the
report into the features used for staging:
\begin{equation}
  t=\VLM\bigl(x;\pr{ocr}\bigr),\qquad
  \fone=\LM\bigl(t;\pr{feat}\bigr),\qquad
  \ftwo=\LM\bigl(\fone;\pr{post}\bigr),
  \label{eq:front}
\end{equation}
where $t$ is the transcribed (digital) report, $\fone$ the extracted clinicopathological
features, and $\ftwo$ the post-processed features (Section~\ref{sec:features}). A staging
configuration then maps $(\ftwo,c)$ to a predicted stage $\hat y$ and a rationale
(Section~\ref{sec:configs}), and is decoded either with the LLM alone or with EndoRetoMaton
(Section~\ref{sec:erm}). The parameters $\theta$ remain frozen throughout: the pipeline is
adapted to the task only through the prompts and, in EndoRetoMaton, through an external
knowledge base.

All prompts are reproduced in Appendix~\ref{app:prompts}. They differ in how they were
developed. The transcription prompt is a generic instruction without clinical content. The
extraction prompt was curated in collaboration with an expert gynecologic oncologist. The
post-processing, extent, and guideline prompts combine text of the FIGO 2023 guideline
\citep{berek2023figo} with instructions that were developed with the clinical collaborators,
and the Base prompt contains neither.

\begin{table}[tbp]
  \centering
  \caption{Steps of the pipeline and their prompts (Appendix~\ref{app:prompts}). Steps~1--3 are
  shared by all systems. Step~4 is carried out under one of three staging configurations, each
  of which is decoded either with gpt-oss-20b alone (LLM) or with EndoRetoMaton (ERM). The
  level in parentheses is the reasoning effort set in the system message of the prompt. Here
  $c$ denotes the molecular classification, $\hat y$ the predicted stage, which is returned
  with a rationale, and $\rho$ the regular-expression rule that maps the output $o$ of the
  extent call to a bucket $\hat e\in\{1,2\}$; in Dual-ERM, retrieval uses the datastore
  $\cD^{(\hat e)}$ of the selected bucket.}
  \label{tab:pipeline}
  \small
  \setlength{\tabcolsep}{4pt}
  \begin{tabular}{@{}>{\raggedright\arraybackslash}p{2.75cm}
                     >{\raggedright\arraybackslash}p{2.6cm}
                     >{\raggedright\arraybackslash}p{2.45cm}
                     >{\raggedright\arraybackslash}p{4.8cm}@{}}
    \toprule
    Step & Input $\rightarrow$ output & Model & Prompt: content and basis \\
    \midrule
    1.~Transcription      & $x\rightarrow t$         & Claude Sonnet 4.6    & $\pr{ocr}$: generic transcription instructions \\
    2.~Feature extraction & $t\rightarrow\fone$      & gpt-oss-20b (low)    & $\pr{feat}$: template of pathological and molecular fields, curated with a gynecologic oncologist \\
    3.~Post-processing    & $\fone\rightarrow\ftwo$  & gpt-oss-20b (medium) & $\pr{post}$: derivation rules based on the FIGO 2023 guideline and expert feedback \\
    \midrule
    \multicolumn{4}{@{}l}{4.~Stage assignment (one of three configurations)} \\[2pt]
    \quad Base            & $(\ftwo,c)\rightarrow\hat y$ & LLM or ERM (medium) & $\pr{B}$: task statement and output format only \\
    \quad Unified         & $(\ftwo,c)\rightarrow\hat y$ & LLM or ERM (medium) & $\pr{U}$: FIGO 2023 criteria of Stages I--IV and staging instructions from the clinical collaboration \\
    \quad Dual, extent    & $(\ftwo,c)\rightarrow o\rightarrow\hat e$ & gpt-oss-20b (low) & $\pr{E}$: decision rules for the main stage based on the FIGO 2023 guideline; $\hat e=\rho(o)$ \\
    \quad Dual, stage     & $(\ftwo,c)\rightarrow\hat y$ & LLM or ERM (medium) & $\prD{\hat e}$: FIGO 2023 criteria of Bucket~$\hat e$ and the same staging instructions \\
    \bottomrule
  \end{tabular}
\end{table}

\subsection{Data}
\label{sec:data}

We use publicly available pathology reports from the uterine cancer cohort of The Cancer Genome
Atlas (TCGA) \citep{weinstein2013cancer}. We selected 195 reports for which expert gynecologic
oncologists had assigned FIGO 2023 stages according to the revised guidelines
\citep{senguttuvan2024uterine}. Of these, 100 reports, distributed across the FIGO stages,
constitute a development set that was used for prompt development and hyperparameter selection,
and the remaining 95 reports constitute a held-out test set that was used only for the final
evaluation. Table~\ref{tab:distribution} reports the stage distribution of both
sets.\aq{q:table1}

\begin{table}[t]
  \centering
  \caption{Stage distribution of the development (Dev) and test sets, in number of cases. The
  195 reports cover 17 of the 19 stage labels; no case is labeled IA3 or IVC.}
  \label{tab:distribution}
  \begin{tabular}{lrr@{\hspace{2.2em}}lrr@{\hspace{2.2em}}lrr}
    \toprule
    Stage & Dev & Test & Stage & Dev & Test & Stage & Dev & Test \\
    \midrule
    IA1	& 6	& 10 & IIA	& 7	& 3 & IIIB1	& 1	& 0\\
    IA2	& 12 & 14 & IIB	& 10	& 4 & IIIB2	& 4	& 1\\
    IA3	& 0 & 0 & IIC	& 6	& 9 & IIIC1	& 9	& 12 \\
    IA$_{m\mathrm{POLEmut}}$ & 3 & 5 & IIC$_{m\mathrm{p53abn}}$ & 4 & 10 & IIIC2	& 11 & 11\\
    IB	& 2	& 8 & IIIA1	& 8	& 1 & IVA	& 1	& 0\\
    IC	& 2	& 2 & IIIA2	& 1	& 1 & IVB	& 13 & 4\\
     & & & & & & IVC & 0 & 0\\
    \midrule
           &    &    &        &   &    & Total & 100 & 95 \\
    \bottomrule
  \end{tabular}
\end{table}

\subsection{Transcription, feature extraction, and post-processing}
\label{sec:features}

\paragraph{Transcription.}
The reports are scanned documents. Each report is rendered as page images, and each image is
transcribed by the vision-language model under a transcription prompt $\pr{ocr}$
(Appendix~\ref{app:p-ocr}), which yields the digital report $t$. The prompt asks the model to
identify the structure of the page, to transcribe every section while preserving tables, line
breaks, and special characters, to mark missing table cells, to verify numbers, dates, and
proper nouns, and not to complete lines that are cut off at the edge of the image.
Transcription is kept separate from feature extraction so that the two steps can be refined
independently; this separation allowed the extracted feature set to be revised iteratively in
response to feedback from the clinical team.

\paragraph{Feature extraction.}
The LLM is applied to $t$ under an extraction prompt $\pr{feat}$ that was curated in
collaboration with an expert gynecologic oncologist (Appendix~\ref{app:p-feat}). The prompt
directs the model to the diagnosis section of the report and requests a fixed Markdown template
with the following fields: histological type, histological grade, histological stage as stated in the
report, myometrial invasion (depth of invasion, wall thickness, and percentage), lymphovascular
space invasion (LVSI), cervical stromal invasion, adnexal involvement, uterine serosal
involvement, lymph node metastasis (pelvic, para-aortic, extra-abdominal, and intra-abdominal),
molecular classification, sites of metastasis (vagina, parametria, pelvic and extrapelvic
peritoneum, bladder and bowel mucosa, lungs, liver, brain, and bone), and other important
information. Findings are reported verbatim, benign findings are stated explicitly, and fields
that the report does not mention are marked as not reported. Reports that are too long to be
processed in a single call are divided into chunks. The first chunk is processed with
$\pr{feat}$, and every further chunk with a continuation prompt that completes the previously
extracted fields, preserves populated fields unless the new text contradicts them, and records
contradictions.\aq{q:prompts} The output $\fone$ is the completed template.

\paragraph{Post-processing.}
A second call to the LLM, under a post-processing prompt $\pr{post}$, converts $\fone$ into the
staging input $\ftwo$ (Appendix~\ref{app:p-post}). The prompt was developed from the FIGO 2023
guideline and expert feedback, and it derives the staging variables that the criteria require
wherever the report permits. It appends the aggressiveness of the tumor to the histological
type: low-grade (grade~1 or~2) endometrioid carcinoma is non-aggressive, whereas high-grade
(grade~3) endometrioid, serous, clear cell, mixed, and undifferentiated carcinomas,
carcinosarcoma, and other unusual types are aggressive, and the higher-risk histology
determines the label when several tumors are reported. It derives the percentage of myometrial
invasion from the reported depth of invasion and the thickness of the myometrial wall when the
percentage is not stated, and it assigns reported metastatic deposits to pelvic or extrapelvic
peritoneal metastasis, counting involvement of the omentum as extrapelvic and deposits on the
peritoneal surface of pelvic organs as pelvic. It also applies the LVSI convention described
below and omits fields that are not reported, so that $\ftwo$ is a concise summary of the
reported findings. The molecular classification $c$ of each case was obtained from
\citet{senguttuvan2024uterine} and is supplied as a structured input together with
$\ftwo$.\aq{q:prompts}

\paragraph{LVSI convention.}
The TCGA reports were written under FIGO 2009, which did not use LVSI as a staging criterion and
did not require pathologists to quantify its extent. Applying the strict ISGyP threshold for
substantial LVSI ($\geq$5 vessels or $\geq$10\% of the tumor perimeter) retrospectively to
these reports would systematically understage the cohort. In consultation with the
collaborating clinicians, we therefore adopted the following convention for this cohort. LVSI
described as substantial, extensive, diffuse, massive, multifocal, or present in multiple foci
is treated as substantial, as is LVSI that is reported without any statement of extent
(``present'', ``identified'', ``angiolymphatic invasion''). LVSI explicitly described as focal
is retained as focal, LVSI described as suspicious without a definitive statement is treated as
focal, and reports that do not address LVSI are staged as LVSI-absent. The convention resolves
unstated extent toward the higher stage because under-staging carries the greater clinical
risk, namely that adjuvant therapy is withheld from patients who would benefit from it. It is
implemented in the post-processing prompt, which appends the resulting extent to the LVSI
field. The convention is specific to this legacy cohort; reports written under FIGO 2023 should
be staged with the ISGyP threshold.

\subsection{Staging configurations}
\label{sec:configs}

All staging configurations receive the same input and differ in how FIGO 2023 knowledge is
supplied to the LLM through the prompt. Every prompt of this step has a single input field,
which receives the post-processed features $\ftwo$ together with the molecular classification
$c$, and every staging prompt requests the same output format with four fields: the anatomic
stage, the molecular-integrated stage, the FIGO 2023 stage, and a rationale. We consider three
configurations.

\paragraph{Base (baseline).}
A single prompt $\pr{B}$ states the task and the output format and contains neither the FIGO
2023 criteria nor staging instructions (Appendix~\ref{app:p-base}):
\begin{equation}
  \hat y=\LM\bigl(\ftwo,c;\,\pr{B}\bigr).
  \label{eq:base}
\end{equation}
This configuration measures the staging knowledge that is available from the parameters of the
LLM alone.

\paragraph{Unified.}
A single prompt $\pr{U}$ supplies the guideline for all stages (Appendix~\ref{app:p-unified}):
\begin{equation}
  \hat y=\LM\bigl(\ftwo,c;\,\pr{U}\bigr).
  \label{eq:unified}
\end{equation}
The prompt contains the FIGO 2023 definitions of all stages, substages, and subdivisions from
Stage~I to Stage~IVC, the definitions of the molecular stages \IAmP{} and \IICmP{}, and the
rules for recording the molecular classification, all taken from the guideline. It further
contains eight staging instructions that were developed with the clinical collaborators. These
require that the case be restaged strictly according to FIGO 2023 from the explicitly stated
findings, that the molecular rules be applied only when molecular findings are provided, that
neither the molecular subtype nor the extent of LVSI nor any other detail be inferred, that the
exact FIGO 2023 notation be used, that the most advanced applicable substage be assigned when
several substages of the same stage apply, and that a single final stage be returned.

\paragraph{Dual.}
FIGO 2023 staging is hierarchical, with four main stages, 21 substages, and 9 further
subdivisions.\aq{q:counts} To reduce the set of candidate stages before fine-grained staging,
the Dual configuration first classifies the extent of disease. The extent prompt $\pr{E}$
(Appendix~\ref{app:p-extent}), which is based on the FIGO 2023 guideline, asks the LLM for the
possible main stage by means of ordered rules. The case is assigned to Stage~IV if there is
invasion of the bladder or bowel mucosa, extrapelvic peritoneal metastasis, metastasis to
extra-abdominal lymph nodes, or metastasis to distant organs. Otherwise, it is assigned to
Stage~III if there is local or regional spread beyond the uterus, that is, adnexal, uterine
serosal, vaginal, parametrial, or pelvic peritoneal involvement or metastasis to pelvic or
para-aortic lymph nodes. Otherwise, the disease is confined to the uterus, including the
cervix, and the case is assigned to Stage~I or~II. A regular-expression rule $\rho$ reads the
stage stated in the output $o$ and assigns the case to \emph{Bucket~1} (uterus-confined
disease, Stages I--II) or to \emph{Bucket~2} (metastasized disease, Stages III--IV). The stage
is then assigned under the guideline prompt of the selected bucket:
\begin{equation}
  o=\LM\bigl(\ftwo,c;\,\pr{E}\bigr),\qquad
  \hat e=\rho(o)\in\{1,2\},\qquad
  \hat y=\LM\bigl(\ftwo,c;\,\prD{\hat e}\bigr).
  \label{eq:dual}
\end{equation}
The prompt $\prD{1}$ contains the FIGO 2023 criteria of Stages~I and~II together with the
molecular stages, and $\prD{2}$ contains the criteria of Stages~III and~IV together with the
rule that the molecular classification is recorded but does not modify the stage; both contain
the staging instructions and the output format of $\pr{U}$ (Appendix~\ref{app:p-dual}). The
routing decision $\hat e$ is thus made by a deterministic rule on the output of the extent
call, and the staging call receives the same features as in the other two configurations.

Let $e(y)\in\{1,2\}$ denote the bucket that contains stage $y$. Since $\prD{\hat e}$ presents
only the criteria of Bucket~$\hat e$, the staging call is intended to return a label in
$\cY_{\hat e}$. Whenever it does, a routing error cannot be recovered at the staging step, and
the accuracy of the Dual configuration factorizes as
\begin{equation}
  \Pr\bigl[\hat y=y\bigr]
  =\Pr\bigl[\hat e=e(y)\bigr]\cdot\Pr\bigl[\hat y=y \,\big|\, \hat e=e(y)\bigr]
  \;\le\;\Pr\bigl[\hat e=e(y)\bigr].
  \label{eq:routing}
\end{equation}
The first factor is the accuracy of a binary decision, and the second is the accuracy of
staging within a bucket, for which the candidate set is reduced from $\cY$ to $\cY_1$ or
$\cY_2$. The Dual configuration is therefore advantageous whenever the reduction of the
candidate set outweighs the errors introduced by routing; Section~\ref{sec:results} examines
this trade-off empirically.

\paragraph{Decoding with and without retrieval.}
Each configuration is decoded either with the LLM alone or with EndoRetoMaton
(Section~\ref{sec:erm}), which leaves the prompts unchanged and modifies the next-token
distribution of the staging call.\aq{q:routing} For a configuration
$C\in\{\text{Base},\text{Unified},\text{Dual}\}$, we denote the two resulting systems by
$C$-LLM and $C$-ERM. Dual-ERM, in which $\hat e$ selects both the guideline prompt and the
knowledge base, is the full system proposed in this work.

\subsection{EndoRetoMaton}
\label{sec:erm}

Prompts can state the current guideline and elicit stepwise reasoning, but their effect remains
largely empirical, since model outputs are sensitive to prompt wording and formatting
\citep{sclar2024quantifying,razavi2025benchmarking,loya-etal-2023-exploring}. This sensitivity is of
particular concern in clinical applications, in which the guideline itself is revised over
time. EndoRetoMaton therefore supplies the staging knowledge during decoding as well, by
adapting Local RetoMaton \citep{pmlr-v284-mamidala25a} to FIGO 2023 staging.

\paragraph{Datastore and automaton.}
RetoMaton augments an LLM with an external knowledge base (KB) by organizing a token-level
datastore into an automaton \citep{alon2022neuro}. The LLM encodes the text of the KB. For
a KB case with tokens $w_1,\dots,w_n$ and each position $i<n$, the contextual hidden state
$h_\theta(w_{1:i})$ at the layer immediately preceding the output prediction, at which the
model has aggregated the context required to predict the next token, is stored as a key, and
the next token is stored as its value:
\begin{equation}
  k_i=h_\theta(w_{1:i}),\qquad v_i=w_{i+1}.
  \label{eq:datastore}
\end{equation}
The datastore $\cD$ is the collection of all key--value entries $(k_i,v_i)$ of the KB, and each
entry retains a pointer to its successor $(k_{i+1},v_{i+1})$. Entries with similar keys are
then clustered into states, which induces an automaton over the datastore. Clustering hidden states into the states of an automaton is also the basis of
quantization-based rule extraction from recurrent networks \citep{dave2024stability}.

\paragraph{Retrieval and interpolation.}
At decoding step $t$, the hidden state $h_t$ of the current context serves as the query. A set
$\cN_t\subset\cD$ of at most $k$ neighbors is obtained by following the pointers of the entries
retrieved at step $t-1$, and a full nearest-neighbor search over $\cD$ is performed only when
no pointer is available. The retrieved entries define a next-token distribution
\begin{equation}
  \PERM(y\mid y_{<t})\;\propto\;\sum_{(k_i,v_i)\in\cN_t}\mathbf{1}[v_i=y]\,
  \exp\bigl(-d(k_i,h_t)/\tau\bigr),
  \label{eq:perm}
\end{equation}
where $d$ denotes the distance in the key space and $\tau$ a temperature.\aq{q:kb} This
distribution is interpolated with the next-token distribution $\PLM$ of the LLM using a weight
$\lambda\in(0,1)$:
\begin{equation}
  \Plam(y\mid y_{<t})\;=\;\lambda\,\PERM(y\mid y_{<t})+(1-\lambda)\,\PLM(y\mid y_{<t}),
  \label{eq:interp}
\end{equation}
where the conditioning on the prompt and its input is left implicit. Whereas a few-shot prompt
provides a fixed set of demonstrations for the entire generation, EndoRetoMaton retrieves at
every decoding step, so that each token is conditioned on the staging knowledge closest to the
current context and can be traced to the datastore entries in $\cN_t$. Because this knowledge
is external to the model, corrections, additions, and future revisions of the FIGO guideline
are made in the KB and require no retraining of the LLM. The construction of the datastore and
the automaton follows \citet{alon2022neuro} and \citet{pmlr-v284-mamidala25a}; only the
domain-specific adaptations are described here.

\paragraph{Knowledge bases.}
We construct two KBs, one for Stages I--II and one for Stages III--IV, with datastores
$\cD^{(1)}$ and $\cD^{(2)}$. Each KB consists of augmented cases, and each case comprises a
valid combination of clinicopathological and molecular features, a chain-of-thought trace that
gives the intermediate steps of the stage assignment, the resulting FIGO 2023 stage, and a
guideline-derived rationale.\aq{q:kb} In Dual-ERM, the routed bucket $\hat e$ of
Equation~\ref{eq:dual} selects both the prompt $\prD{\hat e}$ and the datastore
$\cD^{(\hat e)}$, so that retrieval is restricted to the staging knowledge that applies to the
estimated extent of disease. Unified-ERM uses a single EndoRetoMaton together with the prompt
$\pr{U}$, and Base-ERM combines retrieval with the prompt $\pr{B}$.

\paragraph{Output.}
For each report, the system returns the extracted features, the molecular classification, the
anatomic stage, the molecular-integrated stage, the resulting FIGO 2023 stage, and a rationale
that cites the supporting findings, which together allow a clinician to verify the assignment.

\subsection{Properties of the interpolated distribution}
\label{sec:theory}

Equation~\ref{eq:interp} is the only point at which the knowledge base enters decoding, and the
influence of retrieval on a prediction can therefore be characterized directly from it. Such a
characterization is relevant to clinical use in two respects: the datastore may return entries
that do not apply to the case at hand, and the LLM may prefer a label that the guideline does
not define. We establish three properties that address these situations, and we relate them to
the choice of $\lambda$, to the construction of the knowledge bases, and to the experimental
results. Throughout this section we fix a decoding step, omit the conditioning on $y_{<t}$, and
consider arbitrary distributions $\PLM$ and $\PERM$ over the vocabulary $\cV$, with
$\Plam=\lambda\PERM+(1-\lambda)\PLM$ and $0<\lambda<1$; the statements therefore apply to every
configuration of Section~\ref{sec:configs}. Proofs are given in
Appendix~\ref{app:proofs}.\aq{q:theory}

\begin{proposition}[Bounded influence of retrieval]
\label{prop:bounded}
For every token $y\in\cV$,
$(1-\lambda)\,\PLM(y)\le\Plam(y)\le(1-\lambda)\,\PLM(y)+\lambda$. Consequently, the total
variation distance satisfies
$\mathrm{TV}(\Plam,\PLM)=\lambda\,\mathrm{TV}(\PERM,\PLM)\le\lambda$, and
\begin{equation}
  -\log\Plam(y)\;\le\;\min\Bigl\{-\log\PLM(y)+\log\tfrac{1}{1-\lambda},\;\;
                                 -\log\PERM(y)+\log\tfrac{1}{\lambda}\Bigr\}.
  \label{eq:lossbound}
\end{equation}
\end{proposition}

Proposition~\ref{prop:bounded} bounds the effect of erroneous retrieval. If the retrieved
entries do not apply to the current context, the probability of any token decreases by at most
the factor $1-\lambda$, which corresponds to an increase of the per-token loss by at most
$\log\frac{1}{1-\lambda}$. Applied along a sequence, the bound implies that the perplexity of
the interpolated model exceeds that of the LLM by at most the factor $1/(1-\lambda)$ on any
text. Conversely, where retrieval is correct and the LLM is not, the loss exceeds that of
retrieval alone by at most $\log\frac{1}{\lambda}$. The weight $\lambda$ thus governs a
trade-off between robustness to retrieval errors and the capacity to correct the LLM.

\begin{proposition}[Decision threshold]
\label{prop:selective}
Let $a$ be a most probable token under $\PLM$ and let
$\gamma=\PLM(a)-\max_{b\neq a}\PLM(b)$ denote its margin.
\begin{enumerate}[label=(\roman*),topsep=1pt,itemsep=0pt]
  \item If $\gamma\ge\thr$, then $a$ is a most probable token under $\Plam$ for every $\PERM$.
  \item If $\gamma<\thr$, there exists a distribution $\PERM$ for which $a$ is not a most
        probable token under $\Plam$.
  \item If $\PERM$ is the point mass on a token $v$, then $v$ is the unique most probable token
        under $\Plam$ if and only if $\max_{b}\PLM(b)-\PLM(v)<\thr$; if the reverse strict
        inequality holds, $\Plam$ and $\PLM$ have the same most probable tokens.
\end{enumerate}
\end{proposition}

Proposition~\ref{prop:selective} identifies the decisions that retrieval can change. A token
that the LLM prefers with a margin of at least $\lambda/(1-\lambda)$ remains preferred under
any retrieval distribution, and part~(ii) shows that this threshold cannot be improved.
Part~(iii) covers the regime observed in our datastores, in which $\PERM$ is concentrated
almost entirely on the value of the nearest neighbor (Appendix~\ref{app:pertoken}). In this
regime the per-step preference reduces to a comparison between the token preferred by the LLM
and the retrieved token, and the retrieved token prevails exactly when the LLM assigns it a
probability within $\lambda/(1-\lambda)$ of its maximum. Retrieval therefore acts on low-margin
decisions and leaves confident decisions of the LLM unchanged.

\begin{proposition}[Labels outside the guideline]
\label{prop:valid}
Let $V\subseteq\cV$ be the set of tokens that keep the output within the FIGO 2023 label set at
the current step, and suppose that $\PERM(V)=1$. Then:
\begin{enumerate}[label=(\roman*),topsep=1pt,itemsep=0pt]
  \item $\Plam(V^{c})=(1-\lambda)\,\PLM(V^{c})$;
  \item if $\max_{u\notin V}\PLM(u)<\thr\,\max_{v\in V}\PERM(v)$, every most probable token
        under $\Plam$ lies in $V$;
  \item if $\PLM(u)-\max_{v\in V}\PLM(v)>\thr$ for some $u\notin V$, no most probable token
        under $\Plam$ lies in $V$.
\end{enumerate}
\end{proposition}

The premise $\PERM(V)=1$ holds whenever every retrieved neighbor carries a value in $V$. It is
plausible at label positions, because the KBs contain only valid FIGO 2023 stages, but it is not
guaranteed, since a neighbor drawn from a different context may contribute a token that is
valid in its own case and invalid in the current one. Under the premise, part~(i) states that
retrieval never increases the probability of leaving the label set and reduces it by the factor
$1-\lambda$. Part~(ii) gives a condition under which the preferred token is valid; when $\PERM$
is concentrated on a single token, the condition requires only that the LLM assign every
invalid token a probability below approximately $\lambda/(1-\lambda)$. Part~(iii) gives
the converse bound: a preference of the LLM for an invalid token that exceeds
$\lambda/(1-\lambda)$ cannot be overruled by retrieval with weight $\lambda$, which is why the
guideline prompt is needed to bring the LLM within this margin. In Dual-ERM, the
datastore $\cD^{(\hat e)}$ contains only stages of the routed bucket, so the proposition applies
equally with $V$ restricted to the tokens that continue a label in $\cY_{\hat e}$; retrieval
then also lowers the probability of leaving the routed bucket.

\paragraph{Implications for the design.}
Taken together, the propositions characterize EndoRetoMaton as a bounded and selective
correction of the LLM, and they assign complementary roles to the two sources of guideline
knowledge. Retrieval can correct errors of the LLM whose margin is below $\lambda/(1-\lambda)$
but cannot overrule larger ones (Propositions~\ref{prop:selective} and~\ref{prop:valid}(iii)).
The prompt must therefore bring the LLM to within this margin of the correct decision, after
which retrieval can resolve the remaining low-margin errors. This observation motivates the
combination of guideline prompts with retrieval in Unified-ERM and Dual-ERM, and it predicts
that retrieval alone, as in Base-ERM, removes only part of the errors of an LLM that is
prompted without guidelines. Sections~\ref{sec:results} and~\ref{sec:invalid} compare these
predictions with the observed outputs. Table~\ref{tab:lambda} lists the constants of the
propositions for the interpolation weights considered in our experiments. For $\lambda=0.15$,
the value selected on the development set, retrieval can change a decision only if the margin
of the LLM is below 0.176, and a retrieval error increases the per-token loss by at most 0.163
nats; larger weights allow retrieval to overrule more decisions of the LLM at the price of a
weaker robustness guarantee. The propositions are stated for a
single decoding step; Appendix~\ref{app:proofs} relates them to the decoding procedure.

\begin{table}[tbp]
  \centering
  \caption{Constants of Propositions~\ref{prop:bounded}--\ref{prop:valid} for the interpolation
  weights considered. Retrieval can change a decoding decision only if the margin of the LLM is
  below $\lambda/(1-\lambda)$. An erroneous retrieval increases the per-token loss by at most
  $\log\frac{1}{1-\lambda}$, and an erroneous prediction of the LLM costs at most
  $\log\frac{1}{\lambda}$ more than retrieval alone (natural logarithms). The shaded row is the
  weight selected on the development set.}
  \label{tab:lambda}
  \begin{tabular}{cccc}
    \toprule
    $\lambda$ & $\lambda/(1-\lambda)$ & $\log\frac{1}{1-\lambda}$ & $\log\frac{1}{\lambda}$ \\
    \midrule
    \key{0.15} & \key{0.176} & \key{0.163} & \key{1.897} \\
    0.20 & 0.250 & 0.223 & 1.609 \\
    0.25 & 0.333 & 0.288 & 1.386 \\
    0.30 & 0.429 & 0.357 & 1.204 \\
    \bottomrule
  \end{tabular}
\end{table}

% =============================================================================================
\section{Experiments}
\label{sec:experiments}

\subsection{Experimental setup}
\label{sec:setup}

\paragraph{Models and decoding.}
Report PDFs were rendered as 300 DPI PNG images and transcribed to plain text with Claude
Sonnet 4.6 \citep{anthropic2026sonnet46} under a 4,096-token generation limit.\aq{q:ocr} We
selected this model on the basis of the text-recognition performance of Claude Sonnet models in
peer-reviewed evaluations \citep{yang2025cc,crosilla2025benchmarking} and of Sonnet 4.6 on the CC-OCR
v2 benchmark (recognition micro-F1 of 82.90; \citealp{xu2026cc}). All subsequent steps use
gpt-oss-20b \citep{openai2025gptoss}. Because this model reasons step by step natively, all
prompts are zero-shot instructions without CoT demonstrations. The prompts follow the chat
format of the model, with a system message that sets the reasoning effort, a developer message
that contains the task instructions, and a user message that contains the input
(Appendix~\ref{app:prompts}). The reasoning effort is set to low for feature extraction and
extent classification and to medium for post-processing and stage assignment. Generation uses
beam search with
a beam size of 5, a limit of 4,096 tokens, a repetition penalty of 2.0, and early stopping.

\paragraph{Retrieval.}
EndoRetoMaton retrieves $k=512$ nearest neighbors with a temperature of $\tau=1$. The
interpolation weight was selected from $\lambda\in\{0.15,0.20,0.25,0.30\}$ on the development
set, which yielded $\lambda=0.15$; all reported results use this value.

\paragraph{Systems.}
We evaluate the six systems defined in Section~\ref{sec:configs}: Base-LLM, Base-ERM,
Unified-LLM, Unified-ERM, Dual-LLM, and Dual-ERM. All six share Steps~1--3 of
Table~\ref{tab:pipeline} and therefore receive identical features, so that differences between
them are attributable to the staging configuration and to retrieval.

\paragraph{Evaluation.}
We report staging accuracy at the substage level. Numbered subdivisions are collapsed to their
parent substage, so that IA1, IA2, and IA3 are scored as IA and the subdivisions of IIIA, IIIB,
and IIIC are treated analogously, whereas the molecular stages \IAmP{} and \IICmP{} are scored
as separate classes. A prediction is correct if its class matches that of the expert
annotation. For the test set, we additionally report per-stage precision, recall, and F1, the
number of predictions that are not FIGO 2023 labels (Section~\ref{sec:invalid}), and the number
of erroneous predictions whose main stage lies within or outside the extent bucket of the
reference stage.

\paragraph{Compute.}
All experiments were run on a server with an AMD EPYC 7543P 32-core processor and four NVIDIA
RTX A6000 GPUs (48\,GB each).

\begin{figure}[tbp]
  \centering
  \includegraphics[width=0.82\linewidth]{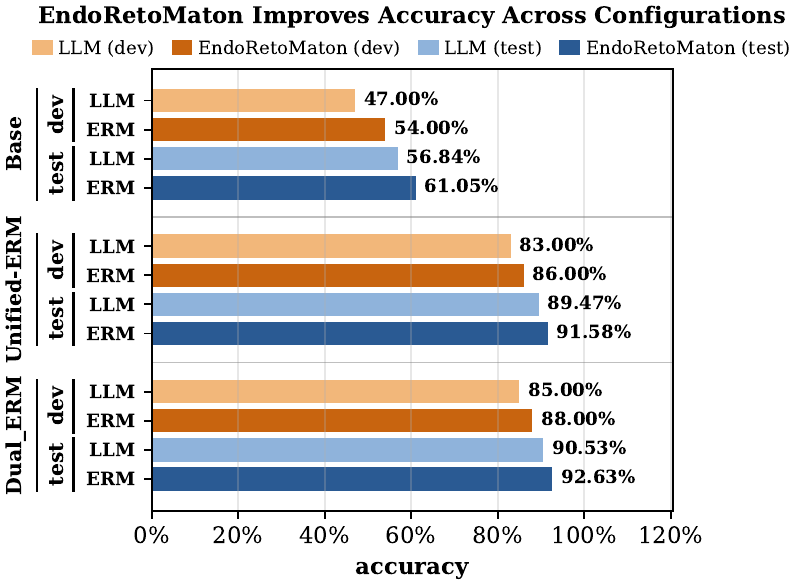}
  \caption{Staging accuracy on the development ($n=100$) and test ($n=95$) sets for the three
  staging configurations, each decoded with the LLM alone (LLM) and with EndoRetoMaton (ERM).
  All configurations receive the same post-processed features and differ in the staging prompt:
  Base uses a prompt that states only the task and the output format, with no FIGO 2023 criteria
  or staging instructions; Unified uses a single prompt that contains the criteria of all stages
  and the staging instructions; and Dual first classifies the extent of disease and then applies
  the guideline prompt, and with ERM the knowledge base, of the selected bucket (Stages I--II or
  Stages III--IV). The groups labeled Base, Unified-ERM, and
  Dual\_ERM in the figure correspond to the Base, Unified, and Dual configurations.}
  \label{fig:accuracy}
\end{figure}

\subsection{Staging accuracy}
\label{sec:results}

\begin{table}[htbp]
  \centering
  \caption{Main results. Accuracy on the development set ($n=100$) and the test set ($n=95$),
  with the number of correctly staged cases in parentheses. For the test set, the table also
  reports the erroneous predictions whose main stage lies within or across the extent bucket of
  the reference stage (Section~\ref{sec:results}) and the predictions that are not FIGO 2023
  labels (Section~\ref{sec:invalid}); hallucinated substages are printed in red. The shaded row
  in bold is the full system, which attains the best value in every column.\aq{q:invalid}}
  \label{tab:main}
  \small
  \setlength{\tabcolsep}{4.6pt}
  \begin{tabular}{llcccccc}
    \toprule
     & & \multicolumn{2}{c}{Accuracy, \% (correct)}
       & \multicolumn{2}{c}{Errors (test)}
       & \multicolumn{2}{c}{Out-of-set (test)} \\
    \cmidrule(lr){3-4}\cmidrule(lr){5-6}\cmidrule(l){7-8}
    Configuration & Decoding & Dev & Test & Within & Across & All & Hallucinated \\
    \midrule
    Base    & LLM & 47.00 (47) & 56.84 (54) & 40 & 1 & 8 & 1 (\hall{IIID}) \\
            & ERM & 54.00 (54) & 61.05 (58) & 36 & 1 & 6 & 1 (\hall{IID}) \\
    \addlinespace[3pt]
    Unified & LLM & 83.00 (83) & 89.47 (85) & 10 & 0 & 2 & 0 \\
            & ERM & 86.00 (86) & 91.58 (87) & 8  & 0 & 1 & 0 \\
    \addlinespace[3pt]
    Dual    & LLM & 85.00 (85) & 90.53 (86) & 9  & 0 & 1 & 0 \\
            & \key{\textbf{ERM}} & \key{\textbf{88.00 (88)}} & \key{\textbf{92.63 (88)}}
            & \key{\textbf{7}} & \key{\textbf{0}} & \key{\textbf{0}} & \key{\textbf{0}} \\
    \bottomrule
  \end{tabular}
\end{table}

Table~\ref{tab:main} and Figure~\ref{fig:accuracy} report the accuracy of the six systems.
Dual-ERM attains the highest accuracy on both the development set (88.00\%) and the test set
(92.63\%, 88 of 95 cases). Relative to Base-LLM, which attains 56.84\% on the test set (54 of
95 cases), it stages 34 additional cases correctly.

\paragraph{Effect of guideline prompts.}
The largest improvement results from including the FIGO 2023 criteria in the prompt. On the
test set, Unified-LLM attains 89.47\% (85 cases) and Dual-LLM 90.53\% (86 cases), compared with
56.84\% for Base-LLM. Partitioning the criteria by extent of disease and staging each case against only the relevant guidelines yields a further
improvement of one test case and two development cases over the Unified configuration, both
with and without retrieval.

\begin{figure}[tbp]
  \centering
  \includegraphics[width=0.84\linewidth]{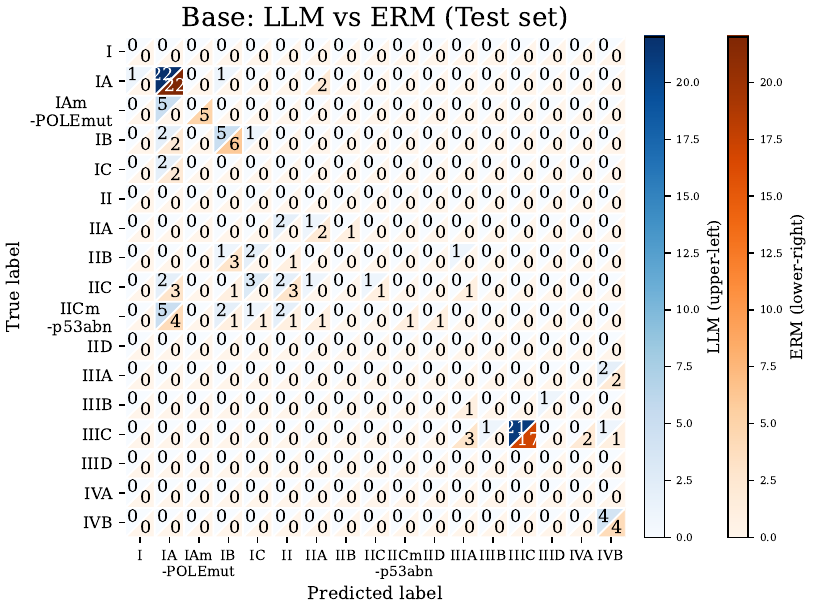}
  \caption{Confusion matrix of the Base configuration on the test set ($n=95$). Rows are
  reference stages and columns are predicted labels. Each cell reports the count for Base-LLM
  (upper left, blue) and for Base-ERM (lower right, orange). Base-LLM stages 54 cases correctly
  and Base-ERM 58. The predicted labels include labels outside FIGO 2023, namely the incomplete
  labels I and II and the hallucinated substages IID and IIID (Table~\ref{tab:main}).}
  \label{fig:cm-base}
\end{figure}

\begin{figure}[tbp]
  \centering
  \includegraphics[width=0.84\linewidth]{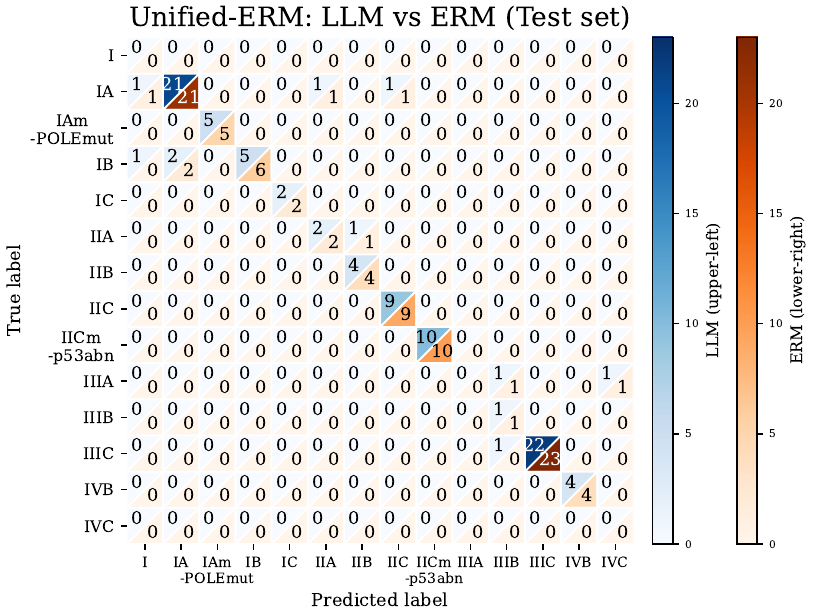}
  \caption{Confusion matrix of the Unified configuration (titled Unified-ERM in the panel) on
  the test set ($n=95$), with cells
  as in Figure~\ref{fig:cm-base}. Unified-LLM stages 85 cases correctly and Unified-ERM 87. The
  incomplete label I is returned twice by Unified-LLM and once by Unified-ERM.}
  \label{fig:cm-unified}
\end{figure}

\begin{figure}[tbp]
  \centering
  \includegraphics[width=0.84\linewidth]{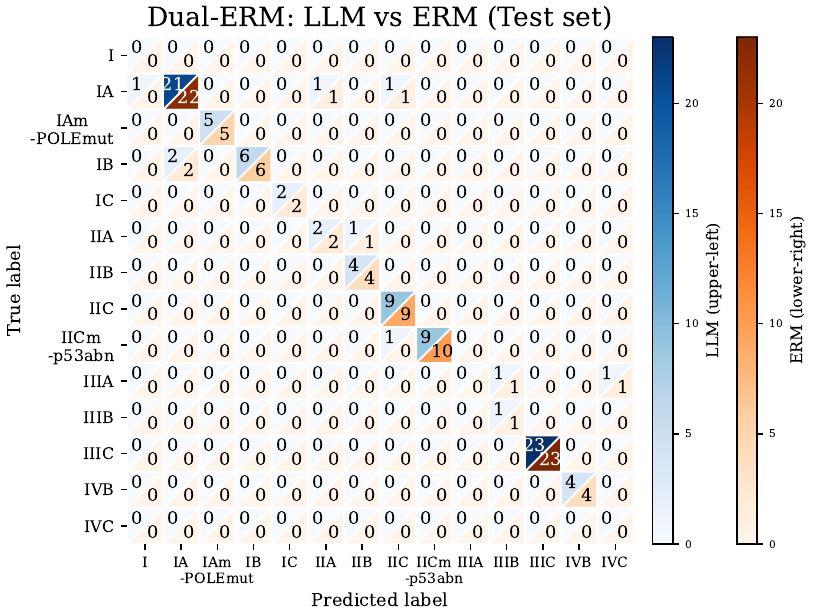}
  \caption{Confusion matrix of the Dual configuration (titled Dual-ERM in the panel) on the
  test set ($n=95$), with cells as
  in Figure~\ref{fig:cm-base}. Dual-LLM stages 86 cases correctly and Dual-ERM 88, and Dual-ERM
  returns no label outside FIGO 2023. The seven errors of Dual-ERM comprise two IA cases
  (assigned IIA and IIC), two IB cases (assigned IA), one IIA case (assigned IIB), and both IIIA
  cases (assigned IIIB and IVC).}
  \label{fig:cm-dual}
\end{figure}

\paragraph{Effect of retrieval.}
EndoRetoMaton improves accuracy in each of the six comparisons, by 4, 2, and 2 cases on the
test set and by 7, 3, and 3 cases on the development set for the Base, Unified, and Dual
configurations, respectively.\aq{q:stats} The extent to which retrieval alters the output
differs markedly between the prompts. According to the cell counts of
Figures~\ref{fig:cm-base}--\ref{fig:cm-dual}, retrieval changes the predicted label of at least
26 of the 95 test cases under the Base prompt, with gains in some stages and losses in others,
but of only two cases under each of the guideline prompts, both of which are
corrections.\aq{q:invalid} This pattern is consistent with
Proposition~\ref{prop:selective}, according to which retrieval alters a decoding decision only
if the margin of the LLM is below $\lambda/(1-\lambda)=0.176$. It suggests that the Base prompt
leaves many label decisions with a low margin, whereas the guideline prompts leave the LLM with
larger margins at most label positions, so that retrieval acts on a small number of low-margin
decisions.\aq{q:theory}
The two sources of guideline knowledge are complementary, as anticipated in
Section~\ref{sec:theory}: the guideline prompt accounts for the largest gain (89.47\% for
Unified-LLM against 61.05\% for Base-ERM), and retrieval adds to it in every configuration.

\paragraph{Extent of disease.}
Table~\ref{tab:main} also separates the erroneous test predictions according to whether their
main stage lies in the extent bucket of the reference stage. Base-LLM and Base-ERM each assign
one Stage~II case to Stage~III. With guideline prompts, no prediction leaves the bucket of its
reference stage in either the Unified or the Dual configuration. For the Dual configuration,
under the condition of Equation~\ref{eq:routing}, this implies that the extent routing was
correct for all 95 test reports,\aq{q:routing} so that the seven errors of Dual-ERM all arise
within a bucket: five among the 65 cases of Stages I--II and two among the 30 cases of Stages
III--IV. The gain of the Dual configuration over the Unified configuration is thus obtained
within the buckets, where the staging call operates on a smaller candidate set with
bucket-specific criteria, as intended by the design.

\paragraph{Per-stage results.}
Figures~\ref{fig:cm-base}--\ref{fig:cm-dual} show the test-set confusion matrices of the three
configurations, and Tables~\ref{tab:dev} and~\ref{tab:test} report precision, recall, and F1
per stage for the Dual configuration. On the test set, the two cases gained by Dual-ERM over
Dual-LLM are an IA case, for which Dual-LLM returned the incomplete label ``I'', and a \IICmP{}
case, which Dual-LLM staged as IIC (Figure~\ref{fig:cm-dual}). On the development set, the net
change by stage is $+2$ for IIIA, $+1$ for IIIB, $+1$ for IVB, and $-1$ for IVA; the single IVA
case is staged correctly by Dual-LLM and incorrectly by Dual-ERM (Table~\ref{tab:dev}). The
seven test cases that Dual-ERM misassigns comprise two IA cases (assigned IIA and IIC), two IB
cases (assigned IA), one IIA case (assigned IIB), and both IIIA cases (assigned IIIB and IVC).
Section~\ref{sec:errors} examines the sources of the residual errors.

\begin{table}[tbp]
  \centering
  \caption{Per-stage precision, recall, and F1 of the Dual configuration on the development set
  ($n=100$). LLM and ERM denote Dual-LLM and Dual-ERM. Where the two systems differ, the higher
  value is in bold, and the ERM cell is shaded green if retrieval increases the value and red
  if it decreases it. Retrieval improves IA, IIIA, IIIB, and IVB and loses the single IVA case,
  which lowers the macro-averaged recall.}
  \label{tab:dev}
  \begin{tabular}{l ccc @{\hspace{1.6em}} ccc @{\hspace{1.6em}} r}
    \toprule
     & \multicolumn{3}{c}{LLM} & \multicolumn{3}{c}{ERM} & \\
    \cmidrule(r{1.6em}){2-4}\cmidrule(r{1.6em}){5-7}
    Stage & Precision & Recall & F1 & Precision & Recall & F1 & Support \\
    \midrule
    IA           & 0.88 & 0.83 & 0.86 & \good{\textbf{0.94}} & 0.83 & \good{\textbf{0.88}} & 18 \\
    \IAmP        & 1.00 & 1.00 & 1.00 & 1.00 & 1.00 & 1.00 & 3 \\
    IB           & 0.67 & 1.00 & 0.80 & 0.67 & 1.00 & 0.80 & 2 \\
    IC           & 1.00 & 0.50 & 0.67 & 1.00 & 0.50 & 0.67 & 2 \\
    IIA          & 0.86 & 0.86 & 0.86 & 0.86 & 0.86 & 0.86 & 7 \\
    IIB          & 1.00 & 1.00 & 1.00 & 1.00 & 1.00 & 1.00 & 10 \\
    IIC          & 0.75 & 1.00 & 0.86 & 0.75 & 1.00 & 0.86 & 6 \\
    \IICmP       & 1.00 & 1.00 & 1.00 & 1.00 & 1.00 & 1.00 & 4 \\
    IIIA         & 0.75 & 0.67 & 0.71 & \good{\textbf{0.80}} & \good{\textbf{0.89}} & \good{\textbf{0.84}} & 9 \\
    IIIB         & 0.57 & 0.80 & 0.67 & \good{\textbf{0.83}} & \good{\textbf{1.00}} & \good{\textbf{0.91}} & 5 \\
    IIIC         & 0.94 & 0.85 & 0.89 & 0.94 & 0.85 & 0.89 & 20 \\
    IVA          & \textbf{0.33} & \textbf{1.00} & \textbf{0.50} & \bad{0.00} & \bad{0.00} & \bad{0.00} & 1 \\
    IVB          & 1.00 & 0.77 & 0.87 & 1.00 & \good{\textbf{0.85}} & \good{\textbf{0.92}} & 13 \\
    IVC          & 0.00 & 0.00 & 0.00 & 0.00 & 0.00 & 0.00 & 0 \\
    \midrule
    Accuracy     &      &      & 0.85 &      &      & \good{\textbf{0.88}} & 100 \\
    Macro avg    & 0.77 & \textbf{0.81} & 0.76 & 0.77 & \bad{0.77} & 0.76 & 100 \\
    Weighted avg & 0.89 & 0.85 & 0.86 & \good{\textbf{0.91}} & \good{\textbf{0.88}} & \good{\textbf{0.89}} & 100 \\
    \bottomrule
  \end{tabular}
\end{table}

\begin{table}[tbp]
  \centering
  \caption{Per-stage precision, recall, and F1 of the Dual configuration on the test set
  ($n=95$), with notation as in Table~\ref{tab:dev}. Retrieval corrects one IA case and one
  \IICmP{} case, and no stage deteriorates. Macro averages are computed over the same 13 labels
  for both systems. The incomplete label ``I'', which Dual-LLM returned for one IA case, is
  scored as an error for IA and is reported in the last row.\aq{q:stats}}
  \label{tab:test}
  \setlength{\tabcolsep}{5.4pt}
  \begin{tabular}{l ccc @{\hspace{1.6em}} ccc @{\hspace{1.6em}} r}
    \toprule
     & \multicolumn{3}{c}{LLM} & \multicolumn{3}{c}{ERM} & \\
    \cmidrule(r{1.6em}){2-4}\cmidrule(r{1.6em}){5-7}
    Stage & Precision & Recall & F1 & Precision & Recall & F1 & Support \\
    \midrule
    IA           & 0.91 & 0.88 & 0.89 & \good{\textbf{0.92}} & \good{\textbf{0.92}} & \good{\textbf{0.92}} & 24 \\
    \IAmP        & 1.00 & 1.00 & 1.00 & 1.00 & 1.00 & 1.00 & 5 \\
    IB           & 1.00 & 0.75 & 0.86 & 1.00 & 0.75 & 0.86 & 8 \\
    IC           & 1.00 & 1.00 & 1.00 & 1.00 & 1.00 & 1.00 & 2 \\
    IIA          & 0.67 & 0.67 & 0.67 & 0.67 & 0.67 & 0.67 & 3 \\
    IIB          & 0.80 & 1.00 & 0.89 & 0.80 & 1.00 & 0.89 & 4 \\
    IIC          & 0.82 & 1.00 & 0.90 & \good{\textbf{0.90}} & 1.00 & \good{\textbf{0.95}} & 9 \\
    \IICmP       & 1.00 & 0.90 & 0.95 & 1.00 & \good{\textbf{1.00}} & \good{\textbf{1.00}} & 10 \\
    IIIA         & 0.00 & 0.00 & 0.00 & 0.00 & 0.00 & 0.00 & 2 \\
    IIIB         & 0.50 & 1.00 & 0.67 & 0.50 & 1.00 & 0.67 & 1 \\
    IIIC         & 1.00 & 1.00 & 1.00 & 1.00 & 1.00 & 1.00 & 23 \\
    IVB          & 1.00 & 1.00 & 1.00 & 1.00 & 1.00 & 1.00 & 4 \\
    IVC          & 0.00 & 0.00 & 0.00 & 0.00 & 0.00 & 0.00 & 0 \\
    \midrule
    Accuracy     &      &      & 0.9053 &    &      & \good{\textbf{0.9263}} & 95 \\
    Macro avg    & 0.75 & 0.78 & 0.76 & 0.75 & \good{\textbf{0.79}} & 0.76 & 95 \\
    Weighted avg & 0.92 & 0.91 & 0.91 & 0.92 & \good{\textbf{0.93}} & \good{\textbf{0.92}} & 95 \\
    \midrule
    Outside FIGO 2023 & \multicolumn{3}{c@{\hspace{1.6em}}}{1 (``I'')} & \multicolumn{3}{c@{\hspace{1.6em}}}{\good{\textbf{0}}} & \\
    \bottomrule
  \end{tabular}
\end{table}

\subsection{Label validity and hallucinated substages}
\label{sec:invalid}

A staging system that is intended for clinical use should return only labels that the guideline
defines. We therefore examine the predictions that are not FIGO 2023 labels, which we refer to
as \emph{out-of-set} labels, and distinguish two types. An \emph{incomplete} label names a main
stage without a substage (I, II). A \emph{hallucinated} label names a substage that FIGO 2023
does not define (IID, IIID). Table~\ref{tab:main} reports the number of out-of-set labels on
the test set.\aq{q:invalid}

Dual-ERM returns a valid FIGO 2023 substage for all 95 test reports. Base-LLM returns eight
out-of-set labels: seven incomplete labels, six of which are ``II'', and the hallucinated
substage IIID for a IIIB case. Both sources of guideline knowledge reduce this number. With
guideline prompts, it decreases to two for Unified-LLM and to one for Dual-LLM, each of which
is the incomplete label ``I'', and no hallucinated substage remains. Retrieval reduces the
number further in every configuration, from eight to six, from two to one, and from one to
zero. Neither source eliminates out-of-set labels by itself: Base-ERM still returns six, among
them the hallucinated substage IID for a \IICmP{} case, and Dual-LLM still returns ``I'' for
one IA case. Dual-ERM, which combines guideline prompts with retrieval, is the only system that
returns no out-of-set label.

These observations agree with Proposition~\ref{prop:valid}. The reduction achieved by
retrieval in every configuration corresponds to part~(i), under which retrieval lowers the
probability of tokens outside the label set. The labels that persist in Base-ERM, including
the hallucinated substage IID, are consistent with part~(iii): without the criteria in the
prompt, the preference of the LLM for an invalid continuation can exceed the margin
$\lambda/(1-\lambda)$ that retrieval is able to overrule. With guideline prompts, the
out-of-set predictions that remain for the LLM are removed by retrieval, as expected for
low-margin decisions, so that the combination of guideline prompts and retrieval yields only
valid labels.\aq{q:theory}

Every out-of-set label is scored as an error for the reference stage of its case.

\subsection{Traceability of retrieval}
\label{sec:tracing}

\begin{figure}[tbp]
  \centering
  \includegraphics[width=\linewidth]{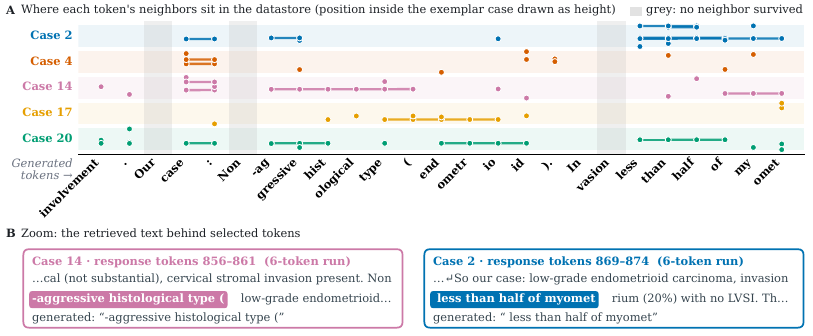}
  \caption{Retrieval trace for one generated output. (A)~Datastore neighbors matched to each
  generated token, grouped by KB case. The height within a band indicates the position inside
  that case, connected points indicate runs in which consecutive tokens follow consecutive
  positions of one case, and grey marks tokens for which no neighbor survived. (B)~The two
  longest runs together with their source text; entire phrases of the output follow a single
  KB case.}
  \label{fig:trace}
\end{figure}

Since retrieval enters decoding through an explicit datastore, each generated token can be
traced to the entries in $\cN_t$ that were retrieved for it. Figure~\ref{fig:trace} shows such
a trace for one output. Runs of consecutive tokens follow consecutive positions of a single KB
case, and the source text underlying the longest runs can be read directly. The trace makes the
contribution of the knowledge base to each generated token explicit, and it identifies the
datastore entries that should be corrected, removed, or updated when they lead to an
undesirable prediction.

We made use of this property during development by means of two window-level scores that are
derived from the per-token probabilities $\PLM$ and $\PERM$ (Appendix~\ref{app:diag}). The
support score $\Csup$ identifies passages that are supported neither by the LLM nor by
retrieval. The lead score $\Clead$ identifies passages in which retrieval favored the generated
tokens more strongly than the LLM did; by Equation~\ref{eq:interp}, it is proportional to the
change that interpolation induced in the probability of these tokens. Applied to stage IB and
IIB cases from early iterations of the pipeline, the support score revealed two gaps, namely
reports that state LVSI without its extent and datastore exemplars that did not state the
molecular class of tumors with no specific molecular profile (NSMP)
(Appendix~\ref{app:gaps}).\aq{q:heldout} We addressed the first gap by adding the LVSI
convention of Section~\ref{sec:features} to the post-processing prompt and the second by
revising the exemplars to state NSMP explicitly. In a further case, which was staged with the
Base prompt (Appendix~\ref{app:a05a}), Base-LLM returned designations that do not exist in FIGO
2023, whereas Base-ERM returned the correct molecular-integrated stage, \IICmP{}.

% =============================================================================================
\section{Error Analysis}
\label{sec:errors}

We reviewed every case in which the predicted stage differed from the expert label,
distinguishing over-staged from under-staged predictions and identifying the clinical findings
that underlie each assignment.\aq{q:heldout} The disagreements arise from four recurring
sources: the hierarchical structure of FIGO staging, narrowly defined stage boundaries,
incomplete reporting, and discrepancy in the clinical annotation.

To assess whether the findings identified in the review were those that determined the
predictions, we used AtMan \citep{deiseroth2023atman}, which perturbs the attention assigned to
selected input tokens and measures the resulting change in the cross-entropy of a target
output. We computed this score for each extracted finding with the reference stage as the
target. In the scores reported here, a positive value indicates a finding that shifts the model
away from the reference stage, and a negative value indicates a finding that supports
it.\aq{q:atman} We then edited the implicated finding in the input and examined whether the
prediction changed to the reference stage.

\subsection{Hierarchical structure of staging}
\label{sec:hierarchy}

\begin{figure}[t]
  \centering
  \includegraphics[width=\linewidth]{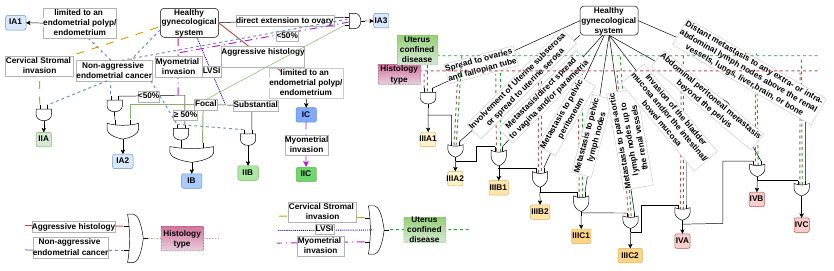}
  \caption{Dependencies between pathological findings and stage assignments in FIGO 2023 for
  Stages I--II (left) and Stages III--IV (right). A stage is determined by a combination of
  findings, and a single higher-order finding, such as distant metastasis, determines the stage
  irrespective of the lower-stage findings.}
  \label{fig:hierarchy}
\end{figure}

FIGO 2023 staging is hierarchical (Figure~\ref{fig:hierarchy}): a single higher-order finding,
such as regional metastasis or involvement of an adjacent organ, supersedes any number of
findings that support a lower stage. Correct staging therefore requires both the identification
of the individual findings and the resolution of their precedence, and a single ambiguous or
misread finding can redirect the entire assignment even when the remaining evidence agrees with
the reference stage.

\begin{figure}[t]
  \centering
  \includegraphics[width=0.84\linewidth]{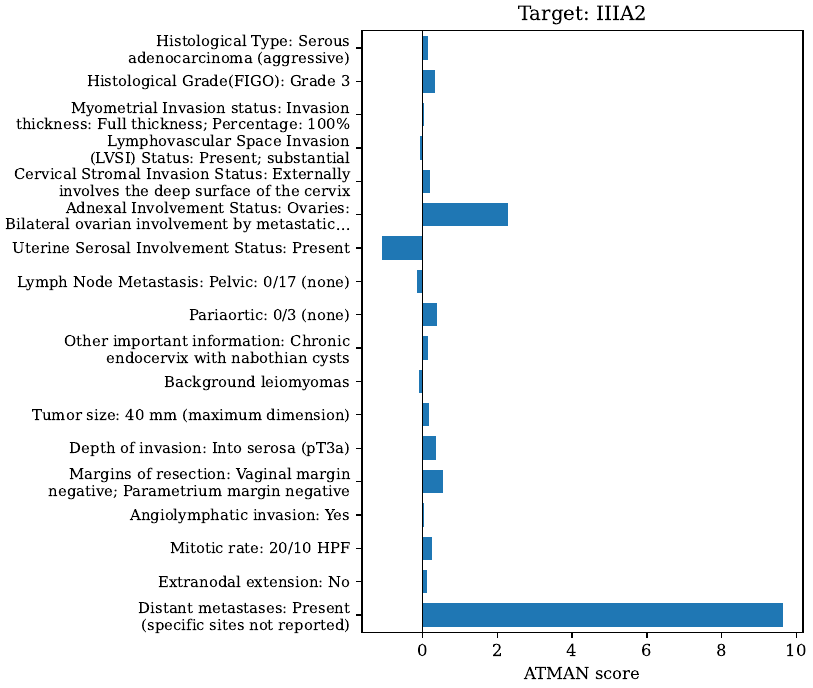}
  \caption{AtMan attribution for case TCGA-BG-A0YV (reference stage IIIA2, predicted stage
  IVC). The figure shows the score of each extracted finding with IIIA2 as the target; positive
  scores indicate findings that shift the model away from IIIA2. The statement ``Distant
  metastases: Present'' receives a score of $+9.65$, more than four times that of any other
  finding, and uterine serosal involvement, the defining criterion of IIIA2, receives the most
  negative score ($-1.08$).}
  \label{fig:atman}
\end{figure}

Case TCGA-BG-A0YV illustrates this behavior. Its reference stage is IIIA2, and the model
assigned IVC both with and without retrieval.\aq{q:a0yv} Clinical review identified uterine
serosal involvement, which supports IIIA2, together with an unsupported mention of distant
metastasis. This mention, which appears among the extracted findings as ``Distant metastases:
Present (specific sites not reported)'', redirected the assignment to IVC and provided its
rationale. Figure~\ref{fig:atman} shows the AtMan scores of the extracted findings with IIIA2
as the target. Uterine serosal involvement, the defining criterion of IIIA2, receives the
strongest score in favor of IIIA2 ($-1.08$), and bilateral adnexal involvement, which by itself
satisfies the IIIA1 criterion, receives a moderate score against it ($+2.29$). The
distant-metastasis statement dominates with a score of $+9.65$, more than four times the
magnitude of any other finding. The reasoning generated by the model reflects the same
mechanism: the statement was mapped directly to the IVC criterion, from which the model
concluded that the overall stage was IVC. AtMan, which has no access to the clinical
annotations, thus isolated the statement that the expert review had independently identified
as ambiguous. When this single finding was disambiguated and the remaining content of the
report was held constant, the prediction changed to IIIA2.

\subsection{Narrowly defined stage boundaries}
\label{sec:boundaries}

A second source of disagreement arises at boundaries that are defined by highly restrictive
criteria, most prominently the boundary between IA3 and IIIA1. Stage IA3 comprises low-grade
endometrioid carcinomas that involve the endometrium and a single ovary and satisfy strict
low-risk criteria. Because the prognosis of such disease is comparable to that of early-stage
cancer \citep{bachelin2025stage}, FIGO 2023 distinguishes it from IIIA1, which applies to all
other cases of ovarian or fallopian tube involvement, including any case that fails a single
IA3 criterion. The boundary is therefore asymmetric: IA3 requires that every criterion be met,
whereas one exclusionary finding places the case in IIIA1.

The clinical review demonstrated the sensitivity of this boundary to a single exclusionary
finding. Several cases that were initially considered IA3 were reclassified as IIIA1 after
further clinician verification identified additional adnexal involvement.\aq{q:ia3} Consensus
among oncologists is difficult to reach in such cases, and since no confirmed IA3 case remained
in our data, model performance at this boundary could not be validated.

\subsection{Legacy reporting under revised criteria}
\label{sec:legacy}

Under FIGO 2023, substantial LVSI raises a non-aggressive, uterus-confined tumor to Stage IIB,
whereas the same tumor with focal or no LVSI remains Stage IA or IB. In 15 of the 17
LVSI-positive cases in the development and test sets, the extent of LVSI was not
stated.\aq{q:lvsi} This is a consequence of applying FIGO 2023 retrospectively to a cohort that
was reported under FIGO 2009, which did not use LVSI for staging; the missing extent reflects
the staging system in use at the time and not a deficiency of reporting. We resolved these
cases with the convention of Section~\ref{sec:features}. Figure~\ref{fig:lvsi} contrasts the
convention with the default behavior of the model, which treats LVSI of unstated extent as
focal.

\begin{figure}[t]
  \centering
  \fbox{\begin{minipage}{0.95\linewidth}\small
    \textbf{LVSI extent interpretation rules}
    \begin{itemize}
      \item ``Angiolymphatic invasion identified'' without extent qualifier $\rightarrow$
            substantial under legacy convention; Stage IIB (non-aggressive histology).
      \item ``Present (multifoci)'' $\rightarrow$ multifocality implies more than a single
            focus; substantial $\rightarrow$ Stage IIB.
      \item ``Present (not focal)'' $\rightarrow$ substantial $\rightarrow$ Stage IIB.
    \end{itemize}
    \vspace{3pt}
    \textbf{Default model behavior when extent is unspecified}
    \begin{itemize}
      \item LVSI is present but not specified as ``substantial''; therefore it can be
            considered focal, satisfying the ``no or focal LVSI'' requirement for Stage IB.
      \item LVSI is present but its extent is not specified; therefore it is treated as ``no
            or focal'' per the staging criteria.
      \item LVSI: Present (not focal) $\rightarrow$ meets the criterion for substantial LVSI.
    \end{itemize}
  \end{minipage}}
  \caption{Treatment of LVSI of unstated extent. Top: interpretation rules of the convention in
  Section~\ref{sec:features}, under which unqualified or multifocal LVSI is treated as
  substantial (Stage IIB for non-aggressive histology). Bottom: default behavior of the model
  when the extent is not specified, under which such LVSI is treated as focal and the lower
  stage is assigned.}
  \label{fig:lvsi}
\end{figure}

More generally, staging criteria will continue to evolve after reports have been written, and
the retrospective application of a revised guideline, whether by human reviewers or by an
automated system, is reproducible only if the restaging conventions are explicit and
documented. The reference annotations illustrate this point: in two cases, the expert-assigned
label appeared inconsistent with the reported pathology with respect to the LVSI
criterion.\aq{q:labels} The criterion itself remains under discussion, as recent evidence
suggests that the recurrence risk associated with focal LVSI is closer to that of substantial
LVSI than to that of absent LVSI \citep{dagher2024oncologic,abu2025nccn}. As consensus
emerges, revised criteria and an abstention outcome for underspecified cases can be
incorporated into the datastore.

\subsection{Annotation discrepancies}
\label{sec:annotation}

Some disagreements could not be characterized as a misapplication of the staging criteria by
the model.\aq{q:labels} Expert labels are themselves interpretations of the available evidence
and are subject to discrepancies, incomplete documentation, and differences in the
interpretation of the FIGO criteria. Although EndoRetoMaton encodes expert clinical knowledge,
it is intended to complement clinical judgment and not to replace it. Because its stepwise
outputs, from the extracted findings to the final stage, relate each disagreement to specific
evidence, a clinician can determine whether a discrepancy constitutes a model error or reflects
a finding that was overlooked during annotation.

\subsection{Interaction of the error sources}
\label{sec:interaction}

The four sources interact. The hierarchy renders individual findings decisive, narrow
boundaries make the assignment sensitive to small differences in these findings, and incomplete
reporting leaves the findings missing or ambiguous. Most of the observed errors arise from this
interaction and not from a single source, and their resolution requires complete reporting and
an explicit treatment of uncertainty in addition to improved staging logic. In particular, when
a finding required for staging is missing or ambiguous, the system should abstain and refer the
case for clinician review instead of returning a confident stage that the reported evidence
does not support.

% =============================================================================================
\section{Future Work}
\label{sec:future}

Publicly available pathology reports with expert-assigned FIGO 2023 stages remain scarce, and
the TCGA reports used in this study predate the 2023 revision, so they frequently omit
features that the revised system requires, such as the extent of LVSI. As reports written under
the revised guideline become available, we will evaluate the pipeline on such contemporary,
real-world data, which will allow a more representative assessment of its performance in
clinical practice. We also plan to extend the datastore to represent underspecified criteria,
so that the system can flag cases in which the reported evidence is insufficient for a stage
assignment.

The design of EndoRetoMaton also allows extensions beyond the present task. Because the domain
knowledge resides entirely in the external KB, the pipeline can be extended beyond staging, for
example to the generation of patient summaries and to the support of treatment
recommendations. The KB can likewise be replaced with the knowledge of another cancer type, so
that the approach can be adapted rapidly to staging in other cancers. More broadly, the
approach can be adapted to medical tasks outside oncology that involve text and follow a
defined set of clinical guidelines, for instance in neurological disorders, diabetes, and other
chronic conditions. These directions will be the focus of our future work.

% =============================================================================================
\section{Conclusion}
\label{sec:conclusion}

We presented EndoRetoMaton, to our knowledge the first neuro-symbolic approach to endometrial
cancer staging, within an end-to-end pipeline for the FIGO 2023 restaging of endometrial cancer
from unstructured pathology reports. By coupling the language understanding and reasoning
capabilities of an LLM with persistent, task-specific guideline knowledge in an external
knowledge base, EndoRetoMaton grounds staging decisions in explicit FIGO 2023 criteria instead
of relying solely on the static parametric knowledge of the model. On 95 held-out TCGA reports,
the full system attained a substage accuracy of 92.63\%, compared with 56.84\% for the same LLM
prompted without guidelines, and retrieval improved on the corresponding prompt-only system in
every configuration. All predictions of the full system were valid FIGO 2023 substages, whereas
the LLM prompted without guidelines returned eight labels outside the staging system, including
a hallucinated substage. The design supports the verification on which clinical trust depends:
the staging knowledge is separate from the model and can be revised or extended without
retraining when the guideline changes, each assignment is accompanied by structured
intermediate outputs and a rationale, each generated token can be traced to the knowledge-base
entries retrieved for it, and the influence of retrieval on each decoding decision is bounded,
with a decision changing only if the margin of the LLM is below $\lambda/(1-\lambda)$ (0.176 for
$\lambda=0.15$). These properties highlight the potential of EndoRetoMaton as a clinical
decision-support tool that facilitates the adoption of the FIGO 2023 staging system. Our error
analysis further shows that the residual errors occur predominantly where a single finding
determines the stage and the report states this finding ambiguously or not at all, which
motivates systems that recognize when the available information is insufficient instead of
forcing a staging decision. The modular design of EndoRetoMaton provides a natural foundation
for such clinician-in-the-loop reasoning and for extending neuro-symbolic decision support to
treatment recommendation, other cancer types, and broader medical applications in which
evolving, rule-based criteria must be applied to heterogeneous clinical narratives. Future work
will therefore focus on abstention mechanisms for ambiguous cases, clinician-guided
clarification and validation, and evaluation on real-world pathology reports.

% =============================================================================================
\section*{Acknowledgments}

John Michael Templeton and Sree Rushitha Santhoshi Mamidala are supported by research start-up
funds and by funding from the State of Florida appropriated to the University of South Florida
Morsani College of Medicine. Adrian Kohut is supported by the Lockwood Fellowship in
Translational Research at the University of South Florida Morsani College of Medicine. Ankur
Mali is supported by a research start-up
fund and in part by the Florida Center of behavior health workforce fund.

\section*{Disclosure}

\textbf{Author contributions.} R.S.M.: methodology, data augmentation, formal analysis,
validation, visualization, writing (original draft). A.K.: clinical supervision writing (review and editing). J.M.T. and
A.M.: conceptualization, supervision, writing (review and editing). J.M.T. and A.M. contributed
equally as principal investigators. 
% All authors have read and agreed to the published version of the manuscript.

\textbf{AI use.} During the preparation of this manuscript, the authors used GPT and Sonnet 5.5
to improve readability. The authors reviewed and edited all AI-assisted content and take full
responsibility for the accuracy and integrity of the published work. AI tools were not used for
data analysis, interpretation, or generation of novel scientific content.

\bibliographystyle{abbrvnat}
\bibliography{sample}

% =============================================================================================
\appendix
\appendixcontentson

\section*{Appendix}
\label{app:overview}

The appendix provides the material that supports the main text. Appendix~\ref{app:diag}
complements Section~\ref{sec:tracing}: it defines the retrieval diagnostics, relates them to
the interpolated distribution of Section~\ref{sec:erm}, and documents how they revealed two
gaps in the knowledge base and what retrieval contributed in two case studies.
Appendix~\ref{app:proofs} proves Propositions~\ref{prop:bounded}--\ref{prop:valid} of
Section~\ref{sec:theory}, on which the interpretation of the results in
Sections~\ref{sec:results} and~\ref{sec:invalid} relies, and states their scope with respect
to the decoding procedure. Appendix~\ref{app:prompts} reproduces the prompts of all pipeline
steps in the order of Table~\ref{tab:pipeline}; their content is described in
Sections~\ref{sec:features} and~\ref{sec:configs}.

\appendixcontents

\section{Retrieval Diagnostics}
\label{app:diag}

At every decoding step, EndoRetoMaton produces an explicit retrieval distribution $\PERM$
(Equation~\ref{eq:perm}), and every retrieved neighbor can be traced to its source case in the
datastore. Section~\ref{sec:tracing} uses this property to trace individual outputs; this
appendix turns it into quantitative diagnostics. Section~\ref{app:signals} lists the signals
that are recorded during decoding. Section~\ref{app:pertoken} derives per-token quantities
from them and relates these to the interpolated distribution of Section~\ref{sec:erm}.
Sections~\ref{app:windows} and~\ref{app:selection} aggregate the per-token quantities into
window-level scores and select the windows that are examined. The remaining sections apply
the scores: Section~\ref{app:gaps} to the gaps in the knowledge base that are reported in
Section~\ref{sec:tracing}, and Sections~\ref{app:a0m2} and~\ref{app:a05a} to two case studies.

\subsection{Recorded signals}
\label{app:signals}

At every decoding step we record:
\begin{enumerate}
  \item the retrieval result: the candidate entries used by the retrieval component, the 128
        nearest of them, and their distances from the query;
  \item whether a FAISS search was run at that step;
  \item how beam search reordered the beams;
  \item the token generated at that step;
  \item the retrieval and LLM log-probabilities of the 32 most likely next tokens.
\end{enumerate}

\subsection{Per-token quantities}
\label{app:pertoken}

From the signals of Section~\ref{app:signals}, we derive four quantities for each step $t$ of
the winning beam, with generated token $y_t$:
\begin{itemize}
  \item $\PLM(t)=\PLM(y_t\mid y_{<t})$, the probability that the LLM assigned to the generated
        token;
  \item $\PERM(t)=\PERM(y_t\mid y_{<t})$, the probability that the retrieval distribution of
        Equation~\ref{eq:perm} assigned to it;
  \item $d(t)$, the distance from the query to its nearest neighbor;
  \item $s(t)\in\{0,1\}$, which equals 1 if the step required a full FAISS search because no
        pointer was available.
\end{itemize}
If $y_t$ is not among the 32 tokens recorded at step $t$, its probability under both
distributions is negligible, and we set $\PLM(t)=\PERM(t)=0$. With a retrieval temperature of
$\tau=1$ and the distance scales of our datastore, the retrieval distribution is concentrated
almost entirely on the value of the nearest neighbor, so that $\PERM(t)$ is close to 1 if this
neighbor predicts $y_t$ and close to 0 otherwise. This is the regime addressed by
Proposition~\ref{prop:selective}(iii).

From these quantities we define two per-token scores,
\begin{align}
  D(t) &= \bigl(1-\PLM(t)\bigr)\bigl(1-\PERM(t)\bigr), \label{eq:doubt}\\
  L(t) &= \PERM(t)-\PLM(t). \label{eq:lead}
\end{align}
The doubt score $D(t)\in[0,1]$ is large only if both the LLM and retrieval assign a low
probability to the generated token. The retrieval lead $L(t)\in[-1,1]$ is positive if retrieval
favored the generated token more strongly than the LLM did and negative in the opposite case.
Both scores are directly related to the interpolated distribution. By
Equation~\ref{eq:interp},
\begin{equation}
  \Plam(y_t\mid y_{<t})-\PLM(y_t\mid y_{<t})=\lambda\,L(t),
  \label{eq:leadidentity}
\end{equation}
so that $L(t)$ is the change that interpolation induced in the probability of the generated
token, scaled by $1/\lambda$; Proposition~\ref{prop:bounded} bounds this change by $\lambda$ in
absolute value. Moreover, since a convex combination of two numbers in $[0,1]$ is at least
their minimum, and their minimum is at least their product,
\begin{equation}
  D(t)\;\le\;1-\Plam(y_t\mid y_{<t}),
  \label{eq:doubtbound}
\end{equation}
so that a large doubt score certifies that the interpolated model itself assigned substantial
probability to tokens other than the generated one.

\subsection{Window scores}
\label{app:windows}

The per-token scores of Section~\ref{app:pertoken} are aggregated over windows of generated
tokens. Let $T$ be the number of generated tokens. For retrospective analysis we use windows
of $w=20$ tokens,
\begin{equation}
  W_t=\{\,u\in\{1,\dots,T\} : t-10\le u\le t+9\,\}.
\end{equation}
Interior windows contain exactly 20 tokens, and windows near the sequence boundaries are
truncated to the available tokens. The prompt step $t=0$ is excluded from all windows.

The support score is the window mean of the doubt score,
\begin{equation}
  \Csup(t)=\frac{1}{|W_t|}\sum_{u\in W_t} D(u)
          =\frac{1}{|W_t|}\sum_{u\in W_t}\bigl(1-\PLM(u)\bigr)\bigl(1-\PERM(u)\bigr).
  \label{eq:csup}
\end{equation}
The product is taken at each token before averaging, so the score is high only where both
sources are weak at the same positions. $\Csup$ lies in $[0,1]$ and is used on its original
scale, without within-case standardization.

The lead score is the window mean of the retrieval lead,
\begin{equation}
  \Clead(t)=\frac{1}{|W_t|}\sum_{u\in W_t}\bigl(\PERM(u)-\PLM(u)\bigr),
  \label{eq:clead}
\end{equation}
which lies in $[-1,1]$ and is also used on its original scale. High values mark passages in
which retrieval consistently pushed generation toward tokens to which the LLM alone assigned
little probability. Values near zero mark passages in which the two sources agree, and negative
values mark passages led by the LLM. With $\PERM$ concentrated on the nearest neighbor,
$\Clead(t)$ is approximately the fraction of tokens in the window that their nearest neighbor
predicted, minus the mean LLM probability of those tokens.

For each window we also report the mean nearest-neighbor distance and the search frequency,
\begin{equation}
  \bar d(t)=\frac{1}{|W_t|}\sum_{u\in W_t} d(u), \qquad
  \bar s(t)=\frac{1}{|W_t|}\sum_{u\in W_t} s(u).
\end{equation}
They describe how close the available datastore entries were and how often a fresh search was
needed. They help to interpret retrieval behavior but do not enter $\Csup$, because distant
neighbors and frequent searches also occur in passages whose staging implications are
unambiguous.

The two scores capture different behaviors. A token that is predicted by its nearest neighbor
but receives little probability from the LLM ($\PERM\approx 1$, $\PLM\approx 0$) has
$D\approx 0$ and $L\approx 1$, and thus contributes nothing to $\Csup$ and the maximum to
$\Clead$. Accordingly, $\Csup$ identifies passages that were generated without support from
either source, whereas $\Clead$ identifies passages in which the datastore steered generation
away from the preference of the LLM, for example by transferring the resolution of a KB
exemplar to a new case. Because neighbors are reached by following pointers wherever these are
available, support can be followed across a passage and not only at isolated tokens. Both
scores are descriptive: an elevated $\Csup$ marks a passage for closer reading and does not by
itself establish clinical ambiguity or an incorrect stage, since its clinical interpretation
depends on the associated text and on whether stage-defining evidence is available in the
source report.

\subsection{Window selection}
\label{app:selection}

For each score we rank the complete 20-token windows in descending order and greedily select up
to seven non-overlapping windows per case, accepting a window only if it shares no token
position with a window already selected. Ties are resolved in generation order, and truncated
boundary windows are excluded. The score is computed once per candidate window, and no further
moving average is applied. For each selected window we report the mean LLM and retrieval
probabilities, the mean nearest-neighbor distance, the search frequency and the generated text.
The selected passages are then read for unresolved stage-defining evidence and for repeated
consideration of alternative stages. Selection identifies weakly supported passages; it does
not label them as clinically ambiguous.

\subsection{Gaps in the datastore}
\label{app:gaps}

\begin{figure}[t]
  \centering
  \includegraphics[width=0.9\linewidth]{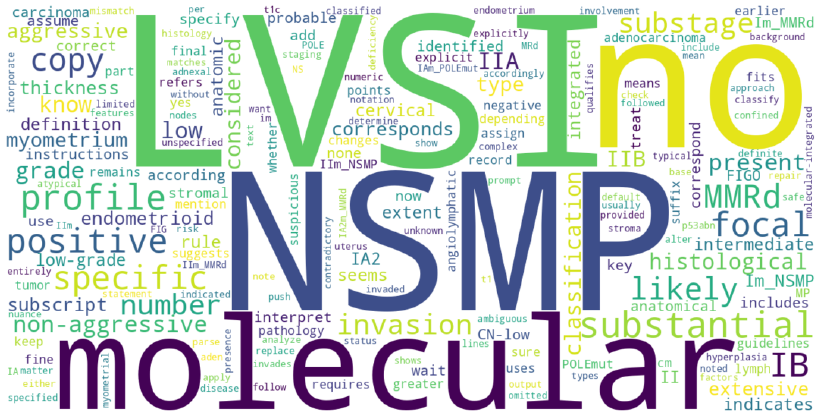}
  \caption{Terms in the least-supported text windows of stage IB and IIB cases. The word cloud
  is computed over the seven windows with the highest $\Csup$ from each of 15 cases (105
  windows)\aq{q:fig10} in early iterations of the pipeline, before LVSI of unstated extent was
  handled and before the datastore exemplars assigned NSMP explicitly. Word size is
  proportional to term frequency across the windows; the most frequent terms include ``LVSI'',
  ``NSMP'', and ``molecular''.}
  \label{fig:wordcloud}
\end{figure}

We first used $\Csup$ to locate weakly supported text in stage IB and IIB cases. Under FIGO
2023, these stages are separated by LVSI: for non-aggressive histological types, a tumor with
myometrial invasion of 50\% or more is staged IB if LVSI is absent or focal and IIB if LVSI is
substantial. From early iterations of the pipeline, we examined the seven windows with the
highest $\Csup$ in each of 15 cases, 105 windows in total; Figure~\ref{fig:wordcloud} displays
the text of these windows as a word cloud. The analysis revealed two gaps.

The first gap concerned cases in which the extent of LVSI was not stated. The early iterations
did not treat these cases explicitly, and no exemplar in the datastore fully supported a stage
for them. The collaborating clinicians specified how such cases should be resolved
(Section~\ref{sec:features}), and once this guidance had been incorporated into the
post-processing of the extracted findings, the affected cases were staged correctly.

The second gap concerned tumors of no specific molecular profile (NSMP), a class that is
assigned by exclusion when molecular testing identifies no \textit{POLE} mutation, no mismatch
repair deficiency, and no p53 abnormality. The model staged these cases correctly, but with
weak support: although the initial datastore contained such cases, its exemplars did not
consistently state the NSMP classification. We therefore revised the existing exemplars to
assign NSMP explicitly.

\subsection{Case study: TCGA-BG-A0M2}
\label{app:a0m2}

\begin{figure}[t]
  \centering
  \includegraphics[width=0.92\linewidth]{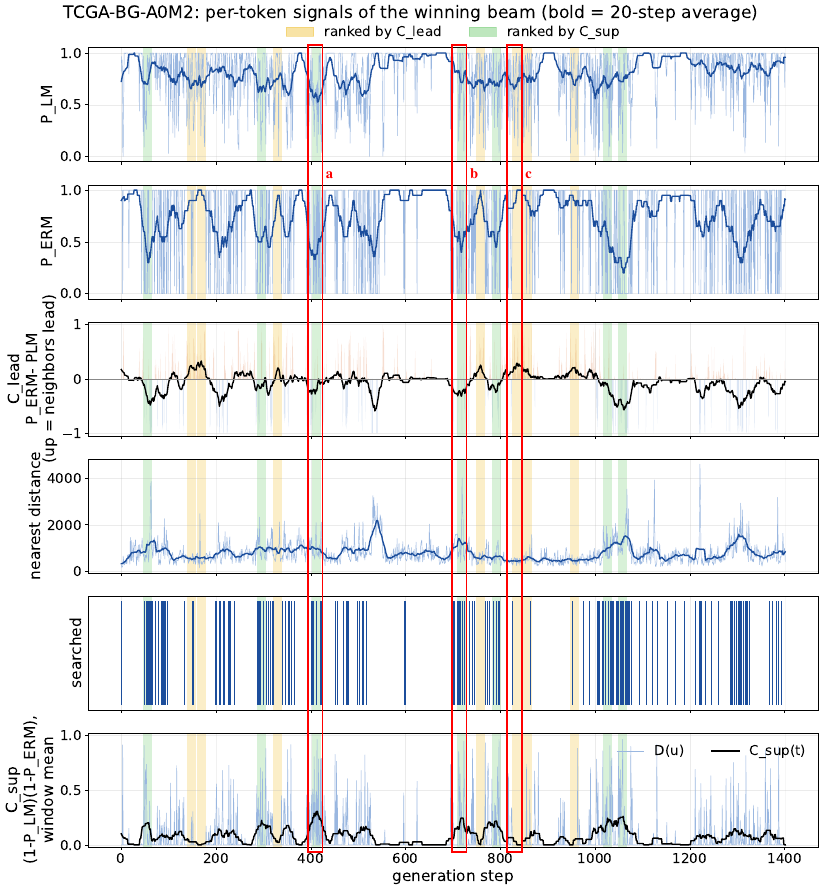}
  \caption{Per-step signals during generation for TCGA-BG-A0M2. From top to bottom: $\PLM$,
  $\PERM$, $\Clead$, distance to the nearest retrieved neighbor, steps that required a full
  nearest-neighbor search, and $\Csup$. Bold lines are 20-step averages. Shading marks the seven
  20-step windows with the highest $\Csup$ (green, weakest support) and the seven with the
  highest $\Clead$ (yellow, retrieval-led). Red boxes mark (a)~the discussion of LVSI of
  unstated extent, (b)~the mapping of the reported molecular result to NSMP, and (c)~the
  application of the NSMP staging rule.}
  \label{fig:a0m2}
\end{figure}

Figure~\ref{fig:a0m2} and Table~\ref{tab:a0m2} show the two scores for TCGA-BG-A0M2, which the
model staged as IB. The output originates from an early iteration whose prompt contained the
guidelines, before LVSI of unstated extent and NSMP were handled explicitly. The windows with
the highest $\Csup$ include those that discuss the extent of LVSI and those that map the
reported molecular result to NSMP. Across these seven windows, $\PERM$ was low (mean 0.40), and
retrieval frequently reverted to a full nearest-neighbor search (34\% of steps). The windows
with the highest $\Clead$ include statements of FIGO 2023 criteria and of the effect of NSMP on
the stage; in these windows, $\PERM$ was high (mean 0.95), and retrieval almost always followed
existing pointers (4\% of steps required a search). The contrast is visible within the NSMP
reasoning itself: $\PERM$ was 0.40 where the model mapped the reported result to NSMP
(Figure~\ref{fig:a0m2}b) and 1.00 where it applied the corresponding staging rule
(Figure~\ref{fig:a0m2}c). Thus, even with the guidelines in the prompt, retrieval strongly
supported the application of staging rules and provided weaker support for the interpretation
of the wording of the report.

Some of the windows with a high $\Csup$ merely restate case-specific findings, for which
limited retrieval support is expected, whereas others pointed to the two gaps described in
Section~\ref{app:gaps}.

\begin{table}[t]
  \centering
  \caption{Selected windows of the output for TCGA-BG-A0M2, ranked by $\Csup$ or $\Clead$. The
  output originates from an early iteration whose prompt contained the guidelines, before LVSI
  of unstated extent and NSMP were handled explicitly. Values are means of the per-step
  quantities over a 20-step window, and each Mean row covers the seven top-ranked windows of its
  group. Searched: proportion of steps that required a full nearest-neighbor search because no
  pointer was available. Retrieval support is low where the model interprets the wording of the
  report (mean $\PERM$ of 0.40) and high where it applies a staging rule (mean $\PERM$ of
  0.95).}
  \label{tab:a0m2}
  \begin{tabular}{p{0.46\linewidth}rrrrr}
    \toprule
    Generated text (excerpt) & $\Csup$ & $\Clead$ & $\PLM$ & $\PERM$ & Searched \\
    \midrule
    \multicolumn{6}{l}{\textit{Highest $\Csup$ (weakest support)}} \\
    ``focal or extensive. We cannot assume it's extensive'' & 0.31 & $-0.19$ & 0.57 & 0.38 & 30\% \\
    ``That likely corresponds to NSMP''                      & 0.25 & $-0.32$ & 0.72 & 0.40 & 35\% \\
    ``LVSI present but unknown extent''                      & 0.22 & $-0.24$ & 0.69 & 0.45 & 20\% \\
    Mean (7 windows)                                         & 0.24 & $-0.26$ & 0.67 & 0.40 & 34\% \\
    \midrule
    \multicolumn{6}{l}{\textit{Highest $\Clead$ (retrieval-led)}} \\
    ``In FIGO 2023, they define''                            & 0.00 & 0.33 & 0.67 & 1.00 & 0\% \\
    ``Since molecular classification is NSMP, we use Stage Im\_NSMP'' & 0.00 & 0.29 & 0.71 & 1.00 & 0\% \\
    ``So for Stage IB, we use Stage Im\_NSMP''               & 0.04 & 0.21 & 0.69 & 0.90 & 5\% \\
    Mean (7 windows)                                         & 0.02 & 0.25 & 0.70 & 0.95 & 4\% \\
    \bottomrule
  \end{tabular}
\end{table}

\subsection{Case study: TCGA-AP-A05A}
\label{app:a05a}

We next used $\Clead$ to examine the contribution of retrieval when the prompt contains no
staging criteria. In the Base configuration, the prompt specifies the output structure,
including a field for the molecular-integrated stage, but provides no FIGO 2023 criteria
(Appendix~\ref{app:p-base}). We selected TCGA-AP-A05A, a case in which the molecular classification changes the stage: a serous
carcinoma with abnormal p53, more than 50\% myometrial invasion, substantial LVSI, and cervical
stromal invasion. Table~\ref{tab:a05a} compares the outputs of Base-ERM and Base-LLM. Base-LLM
recognized the high-risk molecular group but reported designations that do not exist in FIGO
2023 (``IC2'' and ``MIS III''). Base-ERM reported only valid FIGO 2023 stages and assigned the
correct molecular-integrated and overall stage, \IICmP{}, although it reported the anatomic
stage as IIB instead of IIC.

\begin{table}[t]
  \centering
  \caption{Stages generated for TCGA-AP-A05A by Base-ERM and Base-LLM, whose prompt contains no
  FIGO 2023 criteria. Outputs that match the reference are in bold with green shading; labels
  in red with an asterisk are not FIGO 2023 designations.}
  \label{tab:a05a}
  \begin{tabular}{llll}
    \toprule
                               & Reference & Base-ERM & Base-LLM \\
    \midrule
    Anatomic stage             & IIC       & IIB      & \hall{IC2$^{*}$} \\
    Molecular-integrated stage & \IICmP    & \good{\textbf{\IICmP}}   & \hall{MIS III$^{*}$} \\
    Overall FIGO 2023 stage    & \IICmP    & \good{\textbf{\IICmP}}   & \hall{IC2$^{*}$} \\
    \bottomrule
  \end{tabular}
\end{table}

\begin{figure}[t]
  \centering
  \includegraphics[width=0.92\linewidth]{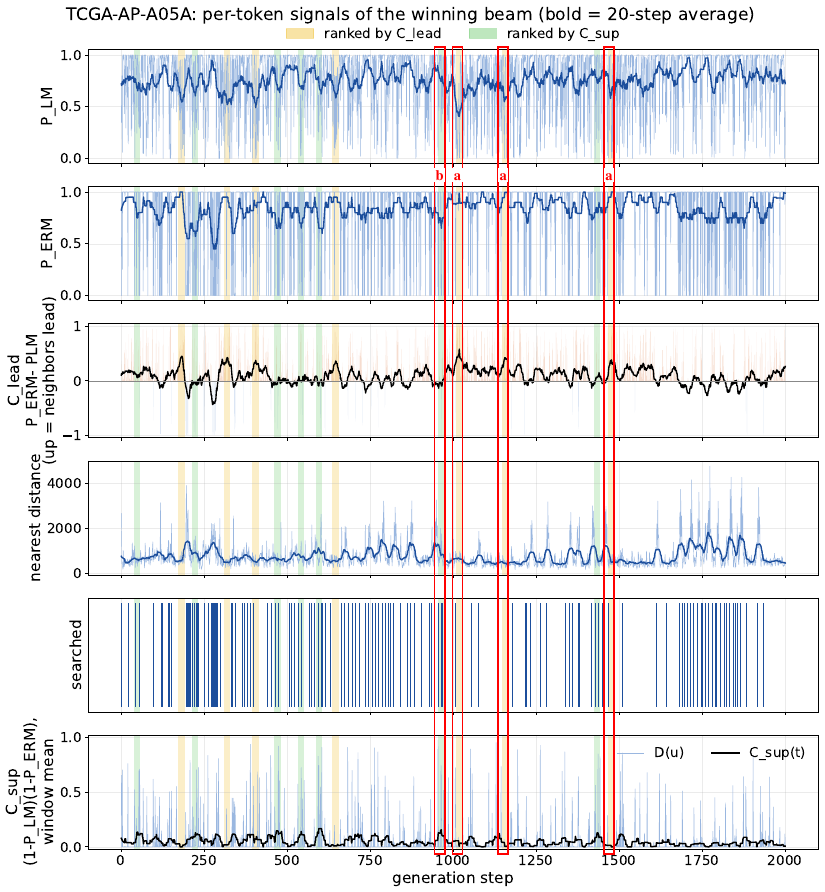}
  \caption{Per-step signals during generation for TCGA-AP-A05A under the Base prompt, which
  contains no FIGO 2023 criteria, with panels, lines, and shading as in Figure~\ref{fig:a0m2}.
  Red boxes mark (a)~retrieval-led windows that contain the correct molecular-integrated stage,
  \IICmP{}, and (b)~the weakly supported window that contains the incorrect anatomic stage,
  IIB.}
  \label{fig:a05a}
\end{figure}

The scores indicate where retrieval contributed (Figure~\ref{fig:a05a}). Three of the seven
windows with the highest $\Clead$, including the top-ranked window, contain the correct label,
``Stage IICm\_p53abn'' (Figure~\ref{fig:a05a}a). In these windows, $\PERM$ was close to 1.00
against a mean $\PLM$ of 0.53, and 2\% of steps required a full search. The incorrect anatomic
conclusion (``So Stage IIB due to aggressive'') falls in the window with the second-highest
$\Csup$ (Figure~\ref{fig:a05a}b; $\Csup=0.16$), in which retrieval did not lead
($\Clead=-0.09$, $\PERM=0.65$) and 15\% of steps required a full search. The correct label was
therefore strongly supported by retrieval, whereas the error occurred where support was among
the weakest in the output.

In this case, retrieval supplied molecular staging knowledge that the LLM alone did not apply,
and it kept the reported stages within the FIGO 2023 system. Over the entire test set,
retrieval reduced the number of out-of-set labels under the Base prompt from eight to six
(Table~\ref{tab:main}).

% =============================================================================================
\clearpage
\section{Proofs for Section~\ref{sec:theory}}
\label{app:proofs}

This appendix proves the propositions of Section~\ref{sec:theory}, to which the diagnostics
of Section~\ref{app:pertoken} also refer. Throughout, $\PLM$ and $\PERM$ are probability
distributions over the vocabulary $\cV$, $0<\lambda<1$, and $\Plam=\lambda\PERM+(1-\lambda)\PLM$. We write $\kappa=\lambda/(1-\lambda)$.

\begin{proof}[Proof of Proposition~\ref{prop:bounded}]
Since $0\le\PERM(y)\le 1$, we have
$(1-\lambda)\PLM(y)\le\Plam(y)\le(1-\lambda)\PLM(y)+\lambda$. From
$\Plam-\PLM=\lambda(\PERM-\PLM)$,
\begin{align*}
  \mathrm{TV}(\Plam,\PLM)
    &=\tfrac12\sum_{y\in\cV}\bigl|\Plam(y)-\PLM(y)\bigr|
     =\lambda\cdot\tfrac12\sum_{y\in\cV}\bigl|\PERM(y)-\PLM(y)\bigr| \\
    &=\lambda\,\mathrm{TV}(\PERM,\PLM)\le\lambda .
\end{align*}
Taking logarithms in $\Plam(y)\ge(1-\lambda)\PLM(y)$ and in $\Plam(y)\ge\lambda\PERM(y)$ yields
the two bounds of Equation~\ref{eq:lossbound}. Applying the first bound at every position of a
sequence $y_{1:T}$ and averaging gives
$-\frac1T\sum_{t}\log\Plam(y_t\mid y_{<t})\le-\frac1T\sum_{t}\log\PLM(y_t\mid y_{<t})
+\log\frac{1}{1-\lambda}$, which is the perplexity statement of Section~\ref{sec:theory}.
\end{proof}

\begin{proof}[Proof of Proposition~\ref{prop:selective}]
(i) For any $b\neq a$,
\[
  \Plam(a)-\Plam(b)=\lambda\bigl(\PERM(a)-\PERM(b)\bigr)+(1-\lambda)\bigl(\PLM(a)-\PLM(b)\bigr)
           \ge-\lambda+(1-\lambda)\gamma ,
\]
because $\PERM(a)-\PERM(b)\ge-1$ and $\PLM(a)-\PLM(b)\ge\gamma$. If $\gamma\ge\kappa$, the
right-hand side is non-negative, so that $\Plam(a)\ge\Plam(b)$ for every $b$.

(ii) Let $b$ attain $\max_{b\neq a}\PLM(b)$ and let $\PERM$ be the point mass on $b$. Then
$\Plam(b)-\Plam(a)=\lambda-(1-\lambda)\gamma$, which is positive if $\gamma<\kappa$.

(iii) Let $\PERM$ be the point mass on $v$. Then $\Plam(v)=(1-\lambda)\PLM(v)+\lambda$ and
$\Plam(b)=(1-\lambda)\PLM(b)$ for every $b\neq v$. Hence $v$ is the unique most probable token
under $\Plam$ if and only if $\max_{b\neq v}\PLM(b)-\PLM(v)<\kappa$. This condition is
equivalent to $\max_{b}\PLM(b)-\PLM(v)<\kappa$: the two maxima coincide unless $v$ is a most
probable token under $\PLM$, in which case both conditions hold. If
$\max_{b}\PLM(b)-\PLM(v)>\kappa$, every most probable token $a$ under $\PLM$ satisfies
$\Plam(a)=(1-\lambda)\PLM(a)>(1-\lambda)\PLM(v)+\lambda=\Plam(v)$, and since $\Plam$ is
proportional to $\PLM$ on $\cV\setminus\{v\}$, the most probable tokens under $\Plam$ are
exactly those under $\PLM$.
\end{proof}

\begin{proof}[Proof of Proposition~\ref{prop:valid}]
(i) Since $\PERM(V^{c})=0$, we obtain
$\Plam(V^{c})=\lambda\PERM(V^{c})+(1-\lambda)\PLM(V^{c})=(1-\lambda)\PLM(V^{c})$.

(ii) Let $v^{\ast}$ maximize $\PERM$ over $V$. For any $u\notin V$ we have $\PERM(u)=0$, and
therefore $\Plam(u)=(1-\lambda)\PLM(u)<\lambda\PERM(v^{\ast})\le\Plam(v^{\ast})$. Hence no token
outside $V$ is a most probable token under $\Plam$.

(iii) For any $v\in V$,
$\Plam(v)\le\lambda+(1-\lambda)\PLM(v)\le\lambda+(1-\lambda)\max_{v'\in V}\PLM(v')
<(1-\lambda)\PLM(u)=\Plam(u)$, where the last equality uses $\PERM(u)=0$. Hence no token in $V$
is a most probable token under $\Plam$.
\end{proof}

\paragraph{Scope.}
The propositions concern a single decoding step. Under greedy decoding,
Proposition~\ref{prop:selective}(i) implies that the interpolated model generates the same
sequence as the LLM whenever every step of that sequence has a margin of at least $\kappa$.
Under beam search, the ranking of complete sequences additionally depends on the accumulated
scores, and the repetition penalty modifies these scores further, so that this sequence-level
statement does not carry over to the decoding procedure used in our experiments.

% =============================================================================================
\section{Prompts}
\label{app:prompts}

This appendix reproduces the prompts verbatim. Text in braces is replaced at run time:
\{report\} by the transcribed report or one of its chunks, \{key\_features\} by the features
that are passed to the step, and \{cur\_date\} by the current date. The tokens
\texttt{<|start|>}, \texttt{<|message|>}, \texttt{<|channel|>}, and \texttt{<|end|>} belong to
the chat format of gpt-oss-20b and delimit the system, developer, user, and assistant
messages.\aq{q:promptissues} The prompts are listed in the order in which they are applied
(Table~\ref{tab:pipeline}): the three prompts that are shared by all systems
(Sections~\ref{app:p-ocr}--\ref{app:p-post}, described in Section~\ref{sec:features}) are
followed by the staging prompts of the Base, Unified, and Dual configurations
(Sections~\ref{app:p-base}--\ref{app:p-dual}, described in Section~\ref{sec:configs}). The
Base prompt of Section~\ref{app:p-base} is also the prompt of the case study in
Section~\ref{app:a05a}.

\subsection{Prompt 1: transcription of a report}
\label{app:p-ocr}

This prompt is a generic transcription instruction and is applied to each page image.

\begin{promptlisting}
\pl{0.0}{Extract all text from this image with perfect accuracy. Let’s work systematically:}
\pl{0.0}{1. First, identify the document structure (headings, paragraphs, tables, lists)}
\pl{0.0}{2. Then, read each section carefully}
\pl{0.0}{3. Preserve the table information accurately.}
\pl{0.0}{4. If a cell is missing indicate it with n/a.}
\pl{0.0}{3. Preserve line breaks, and special characters}
\pl{0.0}{4. Double-check numbers, dates, and proper nouns}
\pl{0.0}{5. If a line is cut off at the bottom of the image, do not attempt to complete or repeat it.}
\pl{0.0}{6. Finally, output the complete text exactly as shown}
\pgap
\pl{0.0}{Please provide the full text transcription:}
\end{promptlisting}

\subsection{Prompt 2: feature extraction}
\label{app:p-feat}

This prompt was curated in collaboration with a gynecologic oncologist.

\begin{promptlisting}
\pl{0.0}{<|start|>system<|message|>You are an expert medical information extraction model specializing in gynecologic oncology.}
\pl{0.0}{Reasoning: low Valid channels: analysis, final. Channel must be included for every message.<|end|>}
\pl{0.0}{<|start|>developer<|message|>Your task is to analyze uterine (endometrial) cancer pathology reports. Identify the diagnosis section and extract only the specific pathologic and molecular features listed below. Respond strictly in the given Markdown structure.}
\pl{0.0}{Instructions:}
\pl{0.0}{Focus on the diagnosis section and gather evidence.}
\pl{0.0}{Fill every heading and subheading with the specific information mentioned in the report.}
\pl{0.0}{If a finding is benign, explicitly state so.}
\pl{0.0}{If a detail is not mentioned, write “Not reported.”}
\pl{0.0}{Report the information verbatim.}
\pl{0.0}{Use concise medical phrasing exactly as written in the report when possible.}
\pl{0.0}{Mention any key information **not already captured** at the end with the heading "Other important information".}
\pl{0.0}{Maintain the same headings and indentation style.}
\pl{0.0}{Output Format}
\pl{0.0}{-{}-{}-}
\pl{0.0}{\#\#\# Key Findings from Pathology Report}
\pl{0.0}{**Histological Type:**}
\pl{0.0}{**Histological Grade(FIGO):**}
\pl{0.0}{**Histological Stage:**}
\pl{0.0}{**Myometrial Invasion status:**}
\pl{0.0}{- Invasion thickness:}
\pl{0.0}{- Wall thickness:}
\pl{0.0}{- Percentage}
\pl{0.0}{**Lymphovascular Space Invasion (LVSI) Status:**}
\pl{0.0}{**Cervical Stromal Invasion Status:**}
\pl{0.0}{**Adnexal Involvement Status:**}
\pl{0.0}{**Uterine Serosal Involvement Status:**}
\pl{0.0}{**Lymph Node Metastasis:**}
\pl{0.0}{- Pelvic:}
\pl{0.0}{- Pariaortic:}
\pl{0.0}{- Extra-abdominal:}
\pl{0.0}{- Intra-abdominal:}
\pl{0.0}{**Molecular Classification:**}
\pl{0.0}{- DNA polymerase epsilon (POLE) mutated:}
\pl{0.0}{- Mismatch repair deficient:}
\pl{0.0}{- Copy number high/p53 abnormal:}
\pl{0.0}{- Copy number low/no specific molecular profile.}
\pl{0.0}{Metastasis:}
\pl{0.0}{- Vagina:}
\pl{0.0}{- Parametria:}
\pl{0.0}{- Pelvic Peritoneal metastasis:}
\pl{0.0}{- Extrapelvic Peritoneal Metastasis:}
\pl{0.0}{- Bladder Mucosa:}
\pl{0.0}{- Intestinal/Bowel Mucosa:}
\pl{0.0}{- Lungs:}
\pl{0.0}{- Liver:}
\pl{0.0}{- Brain:}
\pl{0.0}{- Bone:}
\pl{0.0}{Other important information:}
\pl{0.0}{-{}-{}-}
\pl{0.0}{<|end|>}
\pgap
\pl{0.0}{<|start|>user<|message|>**Input Pathology Report:**}
\pl{0.0}{-{}-{}-}
\pl{0.0}{\{report\}}
\pl{0.0}{-{}-{}-}
\pl{0.0}{<|end|>}
\end{promptlisting}

If the text of a report is too long to be processed in a single prompt on the GPU, it is
divided into chunks. The first chunk is processed with Prompt~2, and every further chunk with
the following continuation prompt (Prompt~2$'$).

\begin{promptlisting}
\pl{0.0}{<|start|>system<|message|>You are an expert medical information extraction model specializing in gynecologic oncology.}
\pl{0.0}{Reasoning: low}
\pl{0.0}{Valid channels: analysis, final. Channel must be included for every message.<|end|>}
\pl{0.0}{<|start|>developer<|message|>Your task is to analyze uterine (endometrial) cancer pathology reports and extract only the specific pathologic and molecular features listed below.}
\pl{0.0}{You have already analyzed and extracted features from first few pages of the report.}
\pl{0.0}{Now, I will provide the remaining pages, which may contain new information or clarifications that modify, refine, or complete the existing extracted fields listed below.}
\pl{0.0}{Respond strictly in the given Markdown structure. Do not restate the report or add commentary.}
\pl{0.0}{Instructions:}
\pl{0.0}{First analyze the report to extract key information.}
\pl{0.0}{Focus on the diagnosis section when present and gather evidence.}
\pl{0.0}{Then analyze the previously extracted information and fill the gaps.}
\pl{0.0}{Preserve existing correct values and append conflicting or more detailed information.}
\pl{0.0}{Never remove populated fields unless they are explicitly contradicted by the new text.}
\pl{0.0}{Add contradictions in the ’Other information’ section.}
\pl{0.0}{Report the information verbatim.}
\pl{0.0}{If a finding is benign, explicitly state so.}
\pl{0.0}{Use concise medical phrasing exactly as written in the report when possible.}
\pl{0.0}{Mention any key information not already captured at the end with the heading "Other important information".}
\pl{0.0}{Maintain the same headings and indentation style.}
\pl{0.0}{<|end|>}
\pl{0.0}{<|start|>user<|message|>**Input Pathology Report:**}
\pl{0.0}{-{}-{}-}
\pl{0.0}{\{report\}}
\pl{0.0}{-{}-{}-}
\end{promptlisting}

\subsection{Prompt 3: post-processing}
\label{app:p-post}

This prompt was developed from the FIGO 2023 guideline publication \citep{berek2023figo} and
expert feedback.

\begin{promptlisting}
\pl{0.0}{<|start|>system<|message|>You are a gynecologic oncology data assistant. Given extracted findings from an endometrial cancer report, your task is derive myometrial invasion percentage, LVSI extent, pelvic and extra-pelvic peritoneal metastasis if not already stated.}
\pl{0.0}{Knowledge cutoff: 2026-2023}
\pl{0.0}{Current date: \{cur\_date\}}
\pl{0.0}{Reasoning: medium}
\pl{0.0}{Valid channels: analysis, final. Channel must be included for every message.<|end|>}
\pl{0.0}{<|start|>developer<|message|>Given key clinical findings from a uterine cancer pathology report, retain the important details and derive based on the instructions:}
\pl{0.0}{1. Maintain the same headings and indentation style.}
\pl{0.0}{2. Do not add additional headings.}
\pl{0.0}{3. Fields that are "Not reported" can be ommitted.}
\pl{0.0}{4. If a finding is not identified, it is a negative and should be kept as is.}
\pl{0.0}{5. State the valid fields verbatim and do not add any commentary or interpretation.}
\pl{0.0}{6. Maintain the same headings and indentation style.}
\pl{0.0}{7. Do not change the reported hystological type but append the aggressiveness.}
\pl{0.0}{8. Non-aggressive histological types are composed of low-grade (grades 1 and 2) Endometrioid carcinoma (EEC).}
\pl{0.0}{9. Aggressive histological types are composed of high-grade EECs (grade 3), serous carcinoma (SC ), clear cell carcinoma (CCC), mixed carcinoma (MC), undifferenti-ated carcinoma (UC), carcinosarcoma (CS), other unusual types,such as mesonephric-like and gastrointestinal mucinous type carcinomas.}
\pl{0.0}{10. If there are multiple cancers reported, indicate aggressiveness based on the higher risk cancer.}
\pl{0.0}{11. Substantial LVSI may be stated as present, identified, angiolymphatic invasion, multifocal, multifoci, substantial, extensive, diffuse or massive. Add ’- subtantial’ to LVSI field.}
\pl{0.0}{12. Focal LVSI may be stated as probable. Add ’- focal’ to LVSI field.}
\pl{0.0}{13. Metastasis can be through direct extension, lymphatic or transcoelomic spread. The mode of spread does not need to be specified but the involved site should be mentioned under the appropriate heading.}
\pl{0.0}{14. If the omentum is involved by carcinoma, then it represents extra-pelvic peritoneal disease and should be captured under a metastasis.}
\pl{0.0}{15. Metastatic deposits, implants, or nodules on the ’peritoneal surface’ of pelvic organs (e.g., sigmoid serosa, bladder serosa, rectal serosa, cul-de-sac, pelvic sidewall) should be recorded as Pelvic Peritoneal Metastasis.}
\pl{0.0}{16. Based on the organs involved indicate the pelvic and extra-pelvic peritoneal metastases in detail.}
\pl{0.0}{17. Do not ommit ’Other important information’ unless it’s already stated in the named fields.}
\pl{0.0}{<|end|>}
\pgap
\pl{0.0}{<|start|>user<|message|>}
\pl{0.0}{Key clinical findings:}
\pl{0.0}{\{key\_features\}}
\pl{0.0}{<|end|>}
\pl{0.0}{<|start|>assistant<|channel|>analysis<|message|>}
\end{promptlisting}

\subsection{Base prompt}
\label{app:p-base}

This prompt states the task and the output format only.

\begin{promptlisting}
\pl{0.0}{<|start|>system<|message|>You are a clinical reasoning model specialized in gynecologic oncology.}
\pl{0.0}{Knowledge cutoff: 2026-2023}
\pl{0.0}{Current date: \{cur\_date\}}
\pl{0.0}{Reasoning: medium}
\pl{0.0}{Valid channels: analysis, final. Channel must be included for every message.<|end|>}
\pl{0.0}{<|start|>developer<|message|>Given key uterine cancer features from a pathology report, determine the FIGO 2023 Uterine Cancer Stage.}
\pl{0.0}{Respond strictly in the given Markdown structure. Do not restate the features or add commentary.}
\pl{0.0}{Output Format}
\pl{0.0}{**Anatomic Stage (FIGO 2023):**}
\pl{0.0}{**Molecular-Integrated Stage (FIGO 2023):**}
\pl{0.0}{**FIGO 2023 Stage:**}
\pl{0.0}{**Rationale:**}
\pl{0.0}{-{}-{}-}
\pl{0.0}{<|end|>}
\pl{0.0}{<|start|>user<|message|>The key features of the pathology report are:}
\pl{0.0}{-{}-{}-}
\pl{0.0}{\{key\_features\}}
\pgap
\pl{0.0}{-{}-{}-}
\pl{0.0}{<|end|>}
\pl{0.0}{<|start|>assistant<|message|>}
\end{promptlisting}

\subsection{Unified prompt}
\label{app:p-unified}

The guideline text is taken from the FIGO 2023 publication, and the instructions are based on
the clinical collaboration.

\begin{promptlisting}
\pl{0.0}{<|start|>system<|message|>You are a clinical reasoning model specialized in gynecologic oncology.}
\pl{0.0}{Knowledge cutoff: 2026-2023}
\pl{0.0}{Current date: \{cur\_date\}}
\pl{0.0}{Reasoning: medium}
\pl{0.0}{Valid channels: analysis, final. Channel must be included for every message.<|end|>}
\pl{0.0}{<|start|>developer<|message|>Given key uterine cancer features from a pathology report with an outdated FIGO 2018 stage, determine the FIGO 2023 Uterine Cancer Stage.}
\pl{0.0}{Respond strictly in the given Markdown structure. Do not restate the features or add commentary.}
\pl{0.0}{Following are FIGO 2023 staging for endometrial carcinoma.}
\pl{0.0}{Stage I Confined to the uterine corpus and ovary.}
\pl{4.5}{Stage IA Disease limited to the endometrium OR non-aggressive histological type, i.e. low-grade endometroid, with invasion of less than half of myometrium with no or focal lymphovascular space involvement (LVSI) OR good prognosis disease.}
\pl{6.0}{Stage IA1 Non-aggressive histological type limited to an endometrial polyp OR confined to the endometrium.}
\pl{6.0}{Stage IA2 Non-aggressive histological types involving less than half of the myometrium with no or focal LVSI.}
\pl{6.0}{Stage IA3 Low-grade endometrioid carcinomas limited to the uterus and ovary.}
\pl{4.5}{Stage IB Non-aggressive histological types with invasion of half or more of the myometrium, and with no or focal LVSI.}
\pl{4.5}{Stage IC Aggressive histological types limited to a polyp or confined to the endometrium.}
\pl{0.0}{Stage II Invasion of cervical stroma without extrauterine =extension OR with substantial LVSI OR aggressive histological types with myometrial invasion. Stage IIA Invasion of the cervical stroma of non-aggressive histological types.}
\pl{4.5}{Stage IIB Substantial LVSI of non-aggressive histological types.}
\pl{4.5}{Stage IIC Aggressive histological types with any myometrial involvement.}
\pl{0.0}{Stage III Local and/or regional spread of the tumor of any histological subtype.}
\pl{4.5}{Stage IIIA Invasion of uterine serosa, adnexa, or both by direct extension or metastasis.}
\pl{6.0}{Stage IIIA1 Spread to ovary or fallopian tube (except when meeting stage IA3 criteria).}
\pl{6.0}{Stage IIIA2 Involvement of uterine subserosa or spread through the uterine serosa.}
\pl{4.5}{Stage IIIB Metastasis or direct spread to the vagina and/or to the parametria or pelvic peritoneum.}
\pl{6.0}{Stage IIIB1 Metastasis or direct spread to the vagina and/or the parametria.}
\pl{6.0}{Stage IIIB2 Metastasis to the pelvic peritoneum.}
\pl{4.5}{Stage IIIC Metastasis to the pelvic or para-aortic lymph nodes or both.}
\pl{6.0}{Stage IIIC1 Metastasis to the pelvic lymph nodes.}
\pl{6.0}{Stage IIIC2 Metastasis to para-aortic lymph nodes up to the renal vessels, with or without metastasis to the pelvic lymph nodes.}
\pl{0.0}{Stage IV Spread to the bladder mucosa and/or intestinal mucosa and/or distance metastasis.}
\pl{4.5}{Stage IVA Invasion of the bladder mucosa and/or the intestinal/bowel mucosa.}
\pl{4.5}{Stage IVB Abdominal peritoneal metastasis beyond the pelvis.}
\pl{4.5}{Stage IVC Distant metastasis, including metastasis to any extra- or intra-abdominal lymph nodes above the renal vessels, lungs, liver, brain, or bone}
\pl{0.0}{FIGO endometrial cancer stage with molecular classification. Stage designation Molecular findings in patients with early endometrial cancer (Stages I and II after surgical staging)}
\pl{0.0}{Stage IAm\_POLEmut: POLEmut endometrial carcinoma, confined to the uterine corpus or with cervical extension, regardless of the degree of LVSI or histological type.}
\pl{0.0}{Stage IICm\_p53abn: p53abn endometrial carcinoma confined to the uterine corpus with any or no myometrial invasion, with or without cervical invasion, and regardless of the degree of LVSI or histological type.}
\pl{0.0}{Good prognosis: pathogenic POLE mutation (POLEmut)}
\pl{0.0}{Intermediate prognosis: mismatch repair deficiency (MMRd)/microsatellite instability and no specific molecular profile (NSMP)}
\pl{0.0}{Poor prognosis: p53 abnormal (p53abn)}
\pl{0.0}{FIGO Stages I and II are based on surgical/anatomical and histological findings. In case the molecular classification reveals POLEmut or p53abn status, the FIGO stage is modified in the early stage of the disease. This is depicted in the}
\pl{0.0}{FIGO stage by the addition of "m" for molecular classification, and a subscript is added to denote POLEmut or p53abn status, as shown below. MMRd or NSMP status do not modify early FIGO stages; however, these molecular classifications should be recorded for the purpose of data collection. When molecular classification reveals MMRd or NSMP, it should be recorded as Stage Im\_MMRd or Stage Im\_NSMP and Stage IIm\_MMRd or Stage IIm\_NSMP.}
\pl{0.0}{Instructions:}
\pl{0.0}{1. Analyze all provided pathological and clinical findings.}
\pl{0.0}{2. Re-stage the case strictly according to FIGO 2023 uterine cancer staging guidelines.}
\pl{0.0}{3. Incorporate all explicitly stated pathological findings.}
\pl{0.0}{4. Apply FIGO 2023 molecular classification rules only when molecular findings are explicitly provided.}
\pl{0.0}{5. Do not infer or assume:}
\pl{4.5}{- Molecular subtype}
\pl{4.5}{- Extent of LVSI}
\pl{4.5}{- Any detail unless explicitly specified}
\pl{0.0}{6. Use the exact FIGO 2023 notation where applicable, including **substages** and molecular suffixes/subtypes explicitly.}
\pl{0.0}{7. If a case satisfies the criteria for multiple substages within the same overall stage, assign the most advanced applicable substage.}
\pl{0.0}{8. Return only one final FIGO 2023 stage designation.}
\pl{0.0}{Output Format}
\pl{0.0}{**Anatomic Stage (FIGO 2023):**}
\pl{0.0}{**Molecular-Integrated Stage (FIGO 2023):**}
\pl{0.0}{**FIGO 2023 Stage:**}
\pl{0.0}{**Rationale:**}
\pl{0.0}{-{}-{}-}
\pl{0.0}{<|end|>}
\pl{0.0}{<|start|>user<|message|>The key features of the pathology report are:}
\pl{0.0}{-{}-{}-}
\pl{0.0}{\{key\_features\}}
\pgap
\pl{0.0}{-{}-{}-}
\pl{0.0}{<|end|>}
\pl{0.0}{<|start|>assistant<|channel|>analysis<|message|>}
\end{promptlisting}

\subsection{Extent-classification prompt}
\label{app:p-extent}

This prompt is based on the FIGO 2023 guideline publication.

\begin{promptlisting}
\pl{0.0}{<|start|>system<|message|>You are a clinical reasoning model specialized in gynecological oncology.}
\pl{0.0}{Knowledge cutoff: 2026-2023}
\pl{0.0}{Current date: \{cur\_date\}}
\pl{0.0}{Reasoning: low}
\pl{0.0}{Valid channels: analysis, final. Channel must be included for every message.<|end|>}
\pl{0.0}{<|start|>developer<|message|>Given key uterine cancer features from a pathology report, determine the extent of the disease.}
\pl{0.0}{Instructions:}
\pl{0.0}{1. If there is distant metastatic disease or invasion of the bladder or bowel mucosa $\rightarrow$ Stage IV.}
\pl{0.0}{- Bladder mucosal invasion}
\pl{0.0}{- Bowel/intestinal mucosal invasion}
\pl{0.0}{- Extrapelvic peritoneal metastasis}
\pl{0.0}{- Extra-abdominal lymph nodes}
\pl{0.0}{- Distant organs (lung, liver, brain, bone, etc.) 2. Else, if there is local or regional spread beyond the uterus $\rightarrow$ Stage III.}
\pl{0.0}{- Adnexal involvement}
\pl{0.0}{- Uterine serosal involvement}
\pl{0.0}{- Vaginal involvement}
\pl{0.0}{- Parametrial involvement}
\pl{0.0}{- Pelvic peritoneal involvement}
\pl{0.0}{- Pelvic lymph nodes}
\pl{0.0}{- Para-aortic lymph nodes}
\pl{0.0}{3. Else, the cancer is confined to the uterus (including the cervix) $\rightarrow$ Stage I or II.}
\pl{0.0}{- Stage I: Confined to the uterine corpus.}
\pl{0.0}{- Stage II: Cervical stromal invasion but no spread beyond the uterus.}
\pl{0.0}{Output Format:}
\pl{0.0}{Possible Stage:}
\pl{0.0}{Rationale:}
\pl{0.0}{-{}-{}-}
\pl{0.0}{<|end|>}
\pl{0.0}{<|start|>user<|message|>The key features of the pathology report are:}
\pl{0.0}{-{}-{}-}
\pl{0.0}{\{key\_features\}}
\pgap
\pl{0.0}{-{}-{}-}
\pl{0.0}{<|end|>}
\pl{0.0}{<|start|>assistant<|message|>}
\end{promptlisting}

The output is passed through a regular expression that assigns the case to Bucket~1
(uterus-confined disease) or to Bucket~2 (metastasized disease).

\subsection{Prompts of the Dual configuration}
\label{app:p-dual}

Both prompts were developed from the FIGO 2023 guideline.

\paragraph{Bucket~1 (uterus-confined disease).}

\begin{promptlisting}
\pl{0.0}{<|start|>system<|message|>You are a clinical reasoning model specialized in gynecologic oncology.}
\pl{0.0}{Knowledge cutoff: 2026-2023}
\pl{0.0}{Current date: \{cur\_date\}}
\pl{0.0}{Reasoning: medium}
\pl{0.0}{Valid channels: analysis, final. Channel must be included for every message.<|end|>}
\pl{0.0}{<|start|>developer<|message|>Given key uterine cancer features from a pathology report, determine the FIGO 2023 Uterine Cancer Stage.}
\pl{0.0}{Respond strictly in the given Markdown structure. Do not restate the features or add commentary.}
\pl{0.0}{Following are FIGO 2023 staging for endometrial carcinoma.}
\pl{0.0}{Stage I Confined to the uterine corpus and ovary.}
\pl{4.5}{Stage IA Disease limited to the endometrium OR non-aggressive histological type, i.e. low-grade endometroid, with invasion of less than half of myometrium with no or focal lymphovascular space involvement (LVSI) OR good prognosis disease.}
\pl{6.0}{Stage IA1 Non-aggressive histological type limited to an endometrial polyp OR confined to the endometrium.}
\pl{6.0}{Stage IA2 Non-aggressive histological types involving less than half of the myometrium with no or focal LVSI.}
\pl{6.0}{Stage IA3 Low-grade endometrioid carcinomas limited to the uterus and ovary.}
\pl{4.5}{Stage IB Non-aggressive histological types with invasion of half or more of the myometrium, and with no or focal LVSI.}
\pl{4.5}{Stage IC Aggressive histological types limited to a polyp or confined to the endometrium.}
\pl{0.0}{Stage II Invasion of cervical stroma without extrauterine extension OR with substantial LVSI OR aggressive histological types with myometrial invasion. Stage IIA Invasion of the cervical stroma of non-aggressive histological types.}
\pl{4.5}{Stage IIB Substantial LVSI of non-aggressive histological types.}
\pl{4.5}{Stage IIC Aggressive histological types with any myometrial involvement.}
\pl{0.0}{FIGO endometrial cancer stage with molecular classification. Stage designation Molecular findings in patients with early endometrial cancer (Stages I and II after surgical staging)}
\pl{0.0}{Stage IAm\_POLEmut: POLEmut endometrial carcinoma, confined to the uterine corpus or with cervical extension, regardless of the degree of LVSI or histological type.}
\pl{0.0}{Stage IICm\_p53abn: p53abn endometrial carcinoma confined to the uterine corpus with any or no myometrial invasion, with or without cervical invasion, and regardless of the degree of LVSI or histological type.}
\pl{0.0}{FIGO Stages I and II are based on surgical/anatomical and histological findings. In case the molecular classification reveals POLEmut or p53abn status, the FIGO stage is modified in the early stage of the disease. This is depicted in the FIGO stage by the addition of "m" for molecular classification, and a subscript is added to denote POLEmut or p53abn status, as shown below. MMRd or NSMP status do not modify early FIGO stages; however, these molecular classifications should be recorded for the purpose of data collection. When molecular classification reveals MMRd or NSMP, it should be recorded as Stage Im\_MMRd or Stage Im\_NSMP and Stage IIm\_MMRd or Stage IIm\_NSMP.}
\pl{0.0}{Instructions:}
\pl{0.0}{1. Analyze all provided pathological and clinical findings.}
\pl{0.0}{2. Re-stage the case strictly according to FIGO 2023 uterine cancer staging guidelines.}
\pl{0.0}{3. Incorporate all explicitly stated pathological findings.}
\pl{0.0}{4. Apply FIGO 2023 molecular classification rules only when molecular findings are explicitly provided.}
\pl{0.0}{5. Do not infer or assume:}
\pl{4.5}{- Molecular subtype}
\pl{4.5}{- Extent of LVSI}
\pl{4.5}{- Any detail unless explicitly specified}
\pl{0.0}{6. Use the exact FIGO 2023 notation where applicable, including **substages** and molecular suffixes/subtypes explicitly.}
\pl{0.0}{7. If a case satisfies the criteria for multiple substages within the same overall stage, assign the most advanced applicable substage.}
\pl{0.0}{8. Return only one final FIGO 2023 stage designation.}
\pl{0.0}{Output Format}
\pl{0.0}{**Anatomic Stage (FIGO 2023):**}
\pl{0.0}{**Molecular-Integrated Stage (FIGO 2023):**}
\pl{0.0}{**FIGO 2023 Stage:**}
\pl{0.0}{**Rationale:**}
\pl{0.0}{-{}-{}-}
\pl{0.0}{<|end|>}
\pl{0.0}{<|start|>user<|message|>The key features of the pathology report are:}
\pl{0.0}{-{}-{}-}
\pl{0.0}{\{key\_features\}}
\pgap
\pl{0.0}{-{}-{}-}
\pl{0.0}{<|end|>}
\pl{0.0}{<|start|>assistant<|channel|>analysis<|message|>}
\end{promptlisting}

\paragraph{Bucket~2 (metastasized disease).}

\begin{promptlisting}
\pl{0.0}{<|start|>system<|message|>You are a clinical reasoning model specialized in gynecologic oncology.}
\pl{0.0}{Knowledge cutoff: 2026-2023}
\pl{0.0}{Current date: \{cur\_date\}}
\pl{0.0}{Reasoning: medium}
\pl{0.0}{Valid channels: analysis, final. Channel must be included for every message.<|end|>}
\pl{0.0}{<|start|>developer<|message|>Given key uterine cancer features from a pathology report, determine the FIGO 2023 Uterine Cancer Stage.}
\pl{0.0}{Respond strictly in the given Markdown structure. Do not restate the features or add commentary.}
\pl{0.0}{Following are FIGO 2023 staging for endometrial carcinoma.}
\pl{0.0}{Stage III Local and/or regional spread of the tumor of any histological subtype.}
\pl{5.0}{Stage IIIA Invasion of uterine serosa, adnexa, or both by direct extension or metastasis.}
\pl{6.0}{Stage IIIA1 Spread to ovary or fallopian tube (except when meeting stage IA3 criteria).}
\pl{6.0}{Stage IIIA2 Involvement of uterine subserosa or spread through the uterine serosa.}
\pl{5.0}{Stage IIIB Metastasis or direct spread to the vagina and/or to the parametria or pelvic peritoneum.}
\pl{6.0}{Stage IIIB1 Metastasis or direct spread to the vagina and/or the parametria.}
\pl{6.0}{Stage IIIB2 Metastasis to the pelvic peritoneum.}
\pl{5.0}{Stage IIIC Metastasis to the pelvic or para-aortic lymph nodes or both.}
\pl{6.0}{Stage IIIC1 Metastasis to the pelvic lymph nodes.}
\pl{6.0}{Stage IIIC2 Metastasis to para-aortic lymph nodes up to the renal vessels, with or without metastasis to the pelvic lymph nodes.}
\pl{0.0}{Stage IV Spread to the bladder mucosa and/or intestinal mucosa and/or distance metastasis.}
\pl{5.0}{Stage IVA Invasion of the bladder mucosa and/or the intestinal/bowel mucosa.}
\pl{5.0}{Stage IVB Abdominal peritoneal metastasis beyond the pelvis.}
\pl{5.0}{Stage IVC Distant metastasis, including metastasis to any extra- or intra-abdominal lymph nodes above the renal vessels, lungs, liver, brain, or bone}
\pl{0.0}{FIGO endometrial cancer stage with molecular classification. Stage designation Molecular findings in patients with early endometrial cancer (Stages I and II after surgical staging)}
\pl{0.0}{Stage IAm\_POLEmut: POLEmut endometrial carcinoma, confined to the uterine corpus or with cervical extension, regardless of the degree of LVSI or histological type.}
\pl{0.0}{Stage IICm\_p53abn: p53abn endometrial carcinoma confined to the uterine corpus with any or no myometrial invasion, with or without cervical invasion, and regardless of the degree of LVSI or histological type.}
\pl{0.0}{Good prognosis: pathogenic POLE mutation (POLEmut)}
\pl{0.0}{Intermediate prognosis: mismatch repair deficiency (MMRd)/microsatellite instability and no specific molecular profile (NSMP)}
\pl{0.0}{Poor prognosis: p53 abnormal (p53abn)}
\pl{0.0}{FIGO Stages III and IV are based on surgical/anatomical findings. The stage category is not modified by molecular classification; however, the molecular classification should be recorded if known. When the molecular classification is known, it should be recorded as Stage IIIm or Stage IVm with the appropriate subscript for the purpose of data collection. For example, when molecular classification reveals p53abn, it should be recorded as Stage IIIm\_p53abn or Stage IVm\_p53abn.}
\pl{0.0}{Instructions:}
\pl{0.0}{1. Analyze all provided pathological and clinical findings.}
\pl{0.0}{2. Re-stage the case strictly according to FIGO 2023 uterine cancer staging guidelines.}
\pl{0.0}{3. Incorporate all explicitly stated pathological findings.}
\pl{0.0}{4. Apply FIGO 2023 molecular classification rules only when molecular findings are explicitly provided.}
\pl{0.0}{5.Do not infer or assume:}
\pl{4.5}{- Molecular subtype}
\pl{4.5}{- Extent of LVSI}
\pl{4.5}{- Any detail unless explicitly specified}
\pl{0.0}{6. Use the exact FIGO 2023 notation where applicable, including **substages** and molecular suffixes/subtypes explicitly.}
\pl{0.0}{7. If a case satisfies the criteria for multiple substages within the same overall stage, assign the most advanced applicable substage.}
\pl{0.0}{8. Return only one final FIGO 2023 stage designation.}
\pl{0.0}{Output Format}
\pl{0.0}{**Anatomic Stage (FIGO 2023):**}
\pl{0.0}{**Molecular-Integrated Stage (FIGO 2023):**}
\pl{0.0}{**FIGO 2023 Stage:**}
\pl{0.0}{**Rationale:**}
\pl{0.0}{-{}-{}-}
\pl{0.0}{<|end|>}
\pl{0.0}{<|start|>user<|message|>The key features of the pathology report are:}
\pl{0.0}{-{}-{}-}
\pl{0.0}{\{key\_features\}}
\pgap
\pl{0.0}{-{}-{}-}
\pl{0.0}{<|end|>}
\pl{0.0}{<|start|>assistant<|channel|>analysis<|message|>}
\end{promptlisting}

\end{document}